\documentclass[10pt,a4paper]{article}

\usepackage[margin=0.80in,top=0.80in,bottom=0.82in]{geometry}
\usepackage{fontspec}
\usepackage[table]{xcolor}
\usepackage{graphicx}
\usepackage{booktabs}
\usepackage{amsmath,amssymb}
\usepackage{array}
\usepackage{enumitem}
\usepackage{caption}
\usepackage{float}
\usepackage{placeins}
\usepackage{needspace}
\usepackage{algorithm}
\usepackage{algpseudocode}
\usepackage{titlesec}
\usepackage{tcolorbox}
\usepackage{fancyhdr}
\usepackage{pifont}
\usepackage{microtype}
\usepackage[colorlinks=true,linkcolor=brandindigo,citecolor=brandindigo,urlcolor=brandindigo]{hyperref}

\definecolor{brandindigo}{HTML}{4F46E5}
\definecolor{branddark}{HTML}{1E1B4B}
\definecolor{indigolight}{HTML}{EEF2FF}
\definecolor{skillblue}{HTML}{2563EB}
\definecolor{skillteal}{HTML}{0D9488}
\definecolor{skillamber}{HTML}{D97706}
\definecolor{skillcoral}{HTML}{E11D48}
\definecolor{skillviolet}{HTML}{7C3AED}
\definecolor{ink}{HTML}{0F172A}
\definecolor{muted}{HTML}{475569}
\definecolor{tblhead}{HTML}{EEF2FF}
\definecolor{tblband}{HTML}{F8FAFC}
\definecolor{ourrow}{HTML}{ECFDF5}
\definecolor{ourborder}{HTML}{0D9488}

\newcommand{\cmark}{\textcolor{skillteal}{\ding{51}}}
\newcommand{\xmark}{\textcolor{muted!65}{\ding{55}}}
\newcommand{\pmark}{\textcolor{skillamber}{\textbf{\textasciitilde}}}

\setlist[itemize]{leftmargin=1.35em,itemsep=0.20em,topsep=0.22em}
\setlist[enumerate]{leftmargin=1.45em,itemsep=0.20em,topsep=0.22em}
\renewcommand{\headrule}{\hbox to\headwidth{\color{brandindigo!35}\leaders\hrule height 0.7pt\hfill}}

\titleformat{\section}{\Large\bfseries\color{branddark}}{\textcolor{brandindigo}{\thesection}}{0.6em}{}
\titleformat{\subsection}{\large\bfseries\color{brandindigo}}{\thesubsection}{0.5em}{}
\titleformat{\subsubsection}{\normalsize\bfseries\color{skillteal}}{\thesubsubsection}{0.45em}{}
\titlespacing*{\section}{0pt}{1.10em}{0.40em}
\titlespacing*{\subsection}{0pt}{0.80em}{0.28em}

\tcbuselibrary{skins}
\newtcolorbox{absbox}{
  enhanced,
  colback=indigolight!55,
  colframe=brandindigo!35,
  borderline west={3pt}{0pt}{brandindigo},
  boxrule=0.5pt,
  arc=5pt,
  left=11pt, right=11pt, top=9pt, bottom=9pt
}

\newtcolorbox{insightbox}[1][Key Takeaway]{
  enhanced,
  colback=ourrow!70,
  colframe=ourborder!45,
  borderline west={3pt}{0pt}{ourborder},
  boxrule=0.5pt,
  arc=4pt,
  left=10pt, right=10pt, top=6pt, bottom=6pt,
  fonttitle=\small\bfseries\color{branddark},
  title={#1}
}

\hypersetup{
  pdftitle={Nav-RUA: A Robot-Use Agent for Generalized Navigation Tasks},
  pdfauthor={Lei Zhang}
}

\begin{document}

\thispagestyle{plain}
\begin{flushleft}
  {\small\bfseries\color{brandindigo} NAV-RUA TECHNICAL REPORT} \hfill {\small\color{muted} December 2026}\\[-0.35em]
  {\color{brandindigo!45}\rule{\textwidth}{1.2pt}}
\end{flushleft}
\vspace{0.25em}

\begin{center}
  {\LARGE\bfseries\color{branddark} Nav-RUA: A Robot-Use Agent for Generalized Navigation Tasks}\\[0.35em]
  {\normalsize\color{muted} One Harness, Four Composable Skills, and a Persistent Scene Atlas}\\[0.40em]
  {\normalsize\bfseries\color{ink} Lei Zhang}\quad{\small\color{muted}(\href{mailto:leizhangbuaa@163.com}{\texttt{leizhangbuaa@163.com}})}\\[0.25em]
  {\small\color{ink}\textbf{Code:}\ \url{https://github.com/leilegelei1/nav-rua}}
\end{center}
\vspace{0.10em}

\begin{absbox}
\small
\textbf{\color{branddark} Abstract.}\quad
A practical indoor service robot must handle diverse, sequential requests---mapping an unfamiliar home, recalling a previously observed object, searching for a new target from scratch, or following natural-language route instructions---without retraining per task or discarding spatial knowledge between sessions.
We present \textbf{Nav-RUA}, a training-free \emph{Robot-Use Agent} harness that unifies all four navigation behaviors on a single frozen vision-language model (\texttt{DeepSeek-V4.1-Flash}) over a shared Model Context Protocol (MCP) tool server and a reloadable, per-scene \textbf{Persistent Scene Atlas}.
Unlike isolated single-task pipelines, Nav-RUA treats spatial memory as cross-task knowledge constructed in two parallel layers inside one canonical-frame SQLite database: a metric-topological layer (log-odds occupancy grid and Generalized Voronoi Diagram frontiers) and a semantic keyframe layer (4D spatially hashed RGB-D keyframes asynchronously annotated with rooms and points of interest by a non-blocking FIFO VLM worker).
Evaluated zero-shot with cleared maps per episode, the exact same harness reaches \textbf{63.0\% SR / 40.2 SPL} (\textbf{3.84 m} geodesic NE) on R2R-CE \texttt{OpenNav-100} and \textbf{58.0\% SR / 24.8 SPL} on 100 MP3D ObjectNav episodes under our custom subset protocol.
In a separate sequential ObjectNav run, the agent queried a retained scene atlas in all 89 episodes with a pre-existing map and inspected stored RGB keyframes in 81 of them.
We further report offline action-budget sensitivity, exact outcome diagnostics, and a balanced visual failure audit distinguishing genuine agent errors from potential benchmark mismatches.
\end{absbox}

\vspace{0.25em}
\begin{figure}[H]
  \centering
  \includegraphics[width=0.92\textwidth]{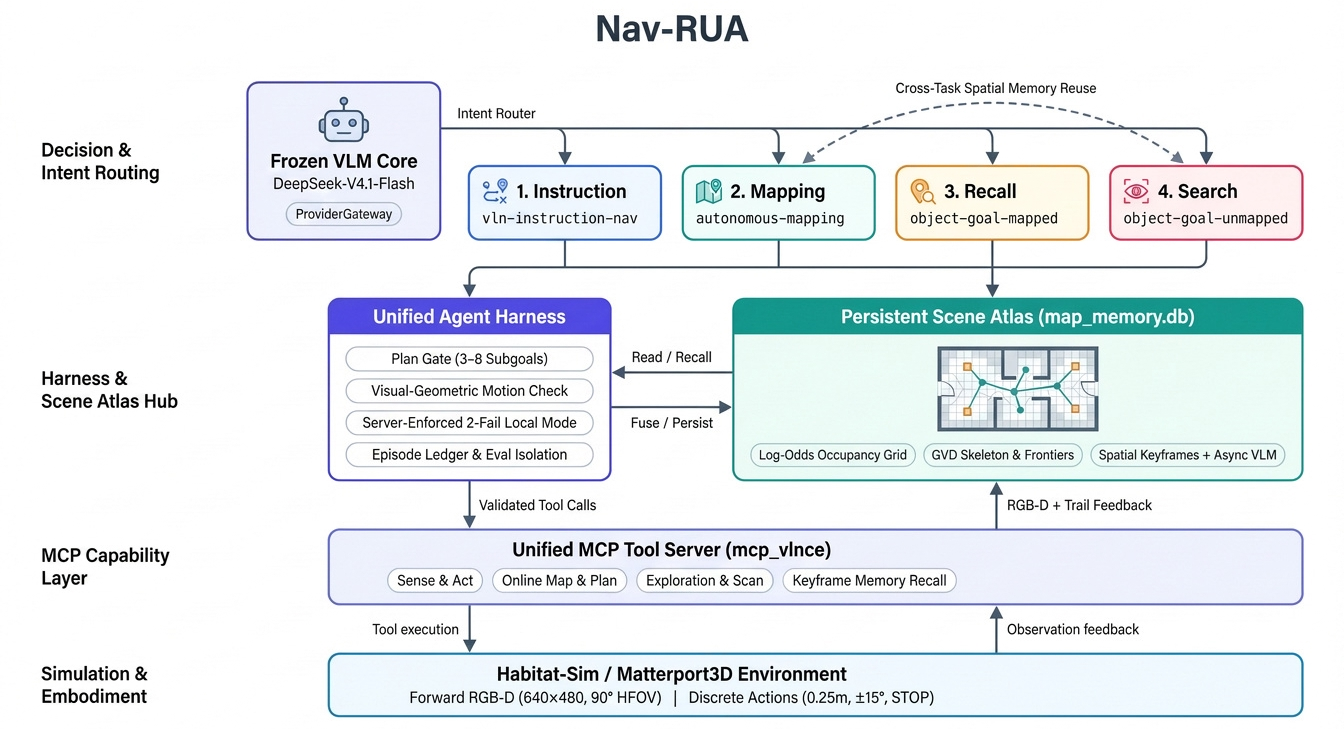}
  \caption{\textbf{Overview of the Nav-RUA Robot-Use Agent architecture.} A single frozen VLM (\texttt{DeepSeek-V4.1-Flash}, decoupled via \texttt{ProviderGateway}) routes intents into four composable navigation skills sharing one \textbf{Unified Agent Harness} and a central \textbf{Persistent Scene Atlas} (\texttt{map\_memory.db}). Spatial knowledge fused during mapping or exploration is persisted in the canonical \texttt{start\_baselink} frame and directly reused by downstream recall and navigation skills over a fixed MCP server (\texttt{mcp\_vlnce}).}
  \label{fig:harness}
\end{figure}

\section{Introduction}

Consider an indoor mobile robot deployed in an unfamiliar home.
Over the course of a single day, its user might ask it to \emph{``Start mapping''} to explore the apartment autonomously, then ask \emph{``Do you remember where the TV is? Take me there,''} later request \emph{``Help me find a spare chair,''} and finally issue a fine-grained route command such as \emph{``Walk past the dining table, go through the kitchen, and stop near the sink.''}
Although the embodiment, RGB-D camera, and physical building remain identical, these requests span four distinct control regimes: autonomous spatial coverage, memory-grounded target recall, active unmapped visual search, and sequential instruction following.
Most importantly, spatial knowledge accumulated while completing one request should serve as direct input to subsequent tasks rather than being discarded when an episode ends.

Existing multi-task navigation systems follow two primary paradigms.
\emph{Trained navigation foundation models}---including NavFoM~\cite{zhang2025navfom}, Uni-NaVid~\cite{zhang2025uninavid}, ABot-N0~\cite{chu2026abot}, OmniNav~\cite{xue2025omninav}, AstraNav-World~\cite{chen2025astranav}, and Qwen-RobotNav~\cite{qwen2026robotnav}---co-train unified policies on millions of trajectories to switch across tasks, with Qwen-RobotNav also incorporating a persistent cross-episode memory.
While strong in inference speed, these systems require massive curated datasets and retraining whenever new behaviors or robot interfaces are added.
Conversely, \emph{training-free agentic frameworks} freeze general-purpose multimodal models and place spatial reliability in an external runtime harness: HarnessVLN~\cite{chen2026harnessvln} pairs frozen frontier models with proposal validation and episode-scoped spatiotemporal memory across VLN-CE and HM3D ObjectNav; Navigent~\cite{zhou2026navigent} pairs frozen \texttt{GPT-6} with a Geometry-Grounded Execution Critic (GEC) and offline self-improvement for high-accuracy R2R-CE instruction following while disabling dense RGB-D mapping; and lifelong memory systems such as GOAT~\cite{chang2023goat}, DynaMem~\cite{liu2024dynamem}, and VTM-Nav~\cite{xu2026vtmnav} focus primarily on persistent object search rather than unifying route instruction following, autonomous mapping, and recall under a single tool-use agent interface.

We introduce \textbf{Nav-RUA}, a unified \emph{Robot-Use Agent} harness that enables autonomous mapping, instruction following, unmapped object search, and history-grounded target recall to cooperate over one persistent spatial representation and one fixed Model Context Protocol (MCP) tool surface (Figure~\ref{fig:harness}).
Instead of treating the four behaviors as disconnected demos, Nav-RUA organizes them as composable declarative skills running on a single frozen lightweight VLM (\texttt{DeepSeek-V4.1-Flash}).
All skills read from and write to a reloadable per-scene \textbf{Persistent Scene Atlas} stored in SQLite, which constructs metric-topological occupancy geometry in parallel with 4D spatially hashed, asynchronously VLM-annotated RGB-D keyframes.

Our main contributions are summarized as follows:
\begin{itemize}
  \item \textbf{A Unified Robot-Use Agent Harness.} We decouple decision making, declarative task skills, deterministic spatial tools, and simulation into a four-layer harness built on a single frozen model (\texttt{DeepSeek-V4.1-Flash}) and one fixed MCP server (\texttt{mcp\_vlnce}). We explicitly separate \emph{prompt-level execution constraints} (subgoal plan gating, visual-geometric motion checks, normalized pixel grounding) from \emph{server-enforced guards} (two-failure local recovery interception, exploration mutual exclusion, and evaluator-truth isolation).
  \item \textbf{Dual-Layer Persistent Scene Atlas Construction and Cross-Episode Access.} We detail a principled construction pipeline that builds a canonical-frame log-odds occupancy/GVD map in parallel with 4D spatially hashed RGB-D keyframes ($\lfloor x/2\text{m}\rfloor, \lfloor y/2\text{m}\rfloor, \lfloor z/2\text{m}\rfloor, \lfloor \psi/60^\circ\rfloor$) enriched off-thread by a bounded FIFO VLM worker without stalling locomotion. We analyze how this persistent geometric-semantic store supports downstream keyframe lookup, 3D backprojection, and fallback to frontier search in sequential ObjectNav episodes.
  \item \textbf{Task-Adaptive Exploration and Execution over One Geometric Substrate.} We show how a single occupancy-GVD-keyframe substrate supports four distinct closed-loop control patterns---background autonomous coverage for mapping, VLM-in-the-loop single-frontier search for unmapped ObjectNav, direct keyframe backprojection for mapped recall, and subgoal-verified floor grounding for instruction following---reaching \textbf{63.0\% SR / 40.2 SPL / 3.84 m geodesic NE} on R2R-CE \texttt{OpenNav-100} and \textbf{58.0\% SR / 24.8 SPL} on MP3D \texttt{ObjectNav-100} zero-shot.
\end{itemize}

\section{Related Work}

\paragraph{Learned Navigation Policies and Foundation Models.}
Vision-and-language navigation (VLN) grounds natural-language route instructions into physical movement~\cite{anderson2018vln}, extended to continuous Matterport3D environments in Habitat-Sim via VLN-CE~\cite{chang2017mp3d,savva2019habitat,krantz2020vlnce,krantz2022sim2sim}.
Object-goal navigation (ObjectNav) asks the robot to locate any instance of a semantic category~\cite{batra2020objectnav}.
Recent video-conditioned policies---NaVid~\cite{zhang2024navid}, Uni-NaVid~\cite{zhang2025uninavid}, NaVILA~\cite{cheng2025navila}, StreamVLN~\cite{wei2025streamvln}, DualVLN~\cite{wei2025dualvln}, and InternVLA-N1~\cite{cai2025internvla}---map RGB streams directly to actions or latent waypoints.
Multi-task navigation foundation models such as NavFoM~\cite{zhang2025navfom}, ABot-N0~\cite{chu2026abot}, OmniNav~\cite{xue2025omninav}, AstraNav-World~\cite{chen2025astranav}, and Qwen-RobotNav~\cite{qwen2026robotnav} further unify VLN, ObjectNav, and exploration via large-scale multi-task training (e.g., 15.6M samples in Qwen-RobotNav).
Open-Nav~\cite{qiao2025opennav} explores zero-shot LLM navigation in VLN-CE and introduces a 100-episode R2R-CE subset for rapid evaluation.

\paragraph{Training-Free Agentic Navigation Frameworks.}
A complementary research line freezes general-purpose multimodal models and invests in runtime orchestration and geometric tooling.
For zero-shot ObjectNav, frontier- and scene-graph-based systems such as VLFM~\cite{yokoyama2024vlfm}, OpenFMNav~\cite{kuang2024openfmnav}, SG-Nav~\cite{yin2024sgnav}, WMNav~\cite{nie2025wmnav}, and CogNav~\cite{cao2024cognav} pair vision-language scoring with online depth maps or 3D scene graphs within a single episode.
Recent agent harnesses generalize further: HarnessVLN~\cite{chen2026harnessvln} validates planner proposals against hierarchical event memory and an episodic spatiotemporal graph across R2R-CE (\texttt{GPT-5.5}) and HM3D-v2 ObjectNav (\texttt{GPT-5.6-luna}); Navigent~\cite{zhou2026navigent} pairs frozen \texttt{GPT-6} with a Geometry-Grounded Execution Critic (GEC) and offline prompt/critic self-improvement to achieve 84.0\% SR / 72.9 SPL on full R2R-CE \texttt{val-unseen}, while intentionally omitting dense RGB-D mapping and object search.

\paragraph{Lifelong Navigation and Persistent Spatial Memory.}
Cross-episode spatial reuse has emerged as a central requirement for long-horizon home robots.
GOAT~\cite{chang2023goat} and GOAT-Bench~\cite{khanna2024goatbench} formulate lifelong multi-modal object navigation with an continually updated instance-aware 3D semantic map and quantify memory-reuse gains across sequential goals.
DynaMem~\cite{liu2024dynamem} constructs an evolving sparse spatio-semantic voxel memory for open-world mobile manipulation and object retrieval.
Most closely related to our training-free persistent memory design, VTM-Nav~\cite{xu2026vtmnav} equips a training-free VLM with a hierarchical visual-topological memory to reuse cross-episode experience specifically for ObjectNav, while Qwen-RobotNav~\cite{qwen2026robotnav} integrates persistent cross-episode memory into a trained multi-task navigation system.
Table~\ref{tab:capabilities} positions \textbf{Nav-RUA} relative to both lines: rather than building a memory pipeline solely for ObjectNav or training a task-specific policy, Nav-RUA exposes a single persistent geometric-semantic SQLite atlas through standardized MCP tools so that autonomous mapping, instruction following, unmapped search, and visual keyframe recall share one training-free harness.

\begin{table}[htbp]
  \centering
  \footnotesize
  \setlength{\tabcolsep}{3.0pt}
  \caption{\textbf{System-level capability comparison.} Prior systems either require large-scale policy training, scope memory to a single episode, or focus on a subset of tasks. Nav-RUA combines a frozen VLM, a standardized MCP tool server, and a persistent geometric-semantic Scene Atlas serving four composable navigation skills.}
  \label{tab:capabilities}
  \begin{tabular}{@{}l l c c c c c c@{}}
    \toprule
    \rowcolor{tblhead}
    \textbf{System} & \textbf{Backbone} & \textbf{Train-Free} & \textbf{MCP} & \textbf{Memory} & \textbf{VLN} & \textbf{ObjNav} & \textbf{Map \& Recall} \\
    \midrule
    Qwen-RobotNav~\cite{qwen2026robotnav} & Qwen3-VL 4B/8B (trained) & \xmark & \xmark & \cmark & \cmark & \cmark & \pmark \\
    \rowcolor{tblband}
    VTM-Nav~\cite{xu2026vtmnav} & Frozen VLM & \cmark & \xmark & \cmark & \xmark & \cmark & \pmark \\
    Navigent~\cite{zhou2026navigent} & Frozen GPT-6 + GEC & \cmark & \xmark & \xmark & \cmark & \xmark & \xmark \\
    \rowcolor{tblband}
    HarnessVLN~\cite{chen2026harnessvln} & Frozen GPT-5.5 / 5.6-luna & \cmark & \xmark & \xmark & \cmark & \cmark & \xmark \\
    \midrule
    \rowcolor{ourrow}
    \textbf{Nav-RUA (Ours)} & \textbf{Frozen DeepSeek-V4.1-Flash} & \cmark & \cmark & \cmark & \cmark & \cmark & \cmark \\
    \bottomrule
  \end{tabular}
\end{table}

\FloatBarrier
\needspace{5\baselineskip}
\section{The Nav-RUA Harness}

\subsection{Four-Layer Separation and Skill Composition}

Nav-RUA separates semantic decision making from deterministic spatial computation through four cleanly decoupled layers (Figure~\ref{fig:harness}):
\begin{enumerate}
  \item \textbf{Decision and Intent-Routing Layer.} A thin system prompt specifies agent identity, canonical coordinate conventions, and intent-to-skill routing. Task procedures live in modular declarative skill specifications (\texttt{SKILL.md}) attached at turn start. A local \texttt{ProviderGateway} translates Responses API tool calls into OpenAI-compatible \texttt{Chat Completions}, keeping the robot stack independent of vendor endpoints. All experiments run on frozen \texttt{DeepSeek-V4.1-Flash}.
  \item \textbf{Unified Agent Harness.} The harness binds ephemeral per-run context (observation history, subgoal checklist, consecutive failure counters) with the persistent Scene Atlas while enforcing evaluator-truth isolation: simulator benchmark \texttt{success} is never exposed to agent tools and is evaluated externally only after \textsc{Stop}.
  \item \textbf{Unified MCP Capability Layer (\texttt{mcp\_vlnce}).} A single streamable-HTTP MCP server exposes four invariant capability groups---Sense \& Act, Online Map \& Plan, Exploration \& Scan, and Keyframe Memory Recall (full primitive listing in Appendix Table~\ref{tab:tools})---over one stateful session owning the mapper, path follower, and background explorer.
  \item \textbf{Simulation and Embodiment Layer.} Habitat-Sim / Matterport3D runs in an isolated HTTP service providing forward RGB-D ($640\times 480$, $90^\circ$ HFOV, $1.25\text{ m}$ camera height), four discrete primitives (\textsc{Stop}, \texttt{MOVE\_FORWARD} $0.25\text{ m}$, \texttt{TURN\_LEFT} $+15^\circ$, \texttt{TURN\_RIGHT} $-15^\circ$), and the canonical \texttt{map\_scene\_id} key so the model never invents map identifiers.
\end{enumerate}

Four declarative skills compose this invariant tool surface without modifying server signatures:
\textcolor{skillblue}{\textbf{Instruction Following (\texttt{vln-instruction-nav})}} decomposes routes into ordered subgoals over an online map;
\textcolor{skillteal}{\textbf{Autonomous Mapping (\texttt{autonomous-mapping})}} supervises background frontier coverage and persists the Scene Atlas;
\textcolor{skillamber}{\textbf{Memory-Based Recall (\texttt{object-goal-mapped})}} queries stored keyframe POIs and plans directly to backprojected 3D targets; and
\textcolor{skillcoral}{\textbf{Unmapped Object Search (\texttt{object-goal-unmapped})}} performs VLM-in-the-loop single-frontier search until visual confirmation.
Crucially, none of Nav-RUA's skills encode a hardcoded simulator stopping radius (such as a $1.0\text{ m}$ metric threshold); termination relies strictly on visual confirmation and close-range approach.

\subsection{Grounded Execution: Prompt Constraints vs.\ Server-Enforced Guards}

To maintain clarity about what the runtime guarantees versus what the frozen VLM is instructed to follow, Nav-RUA explicitly distinguishes \emph{prompt-level execution constraints} from \emph{server-enforced guards} (Algorithm~\ref{alg:vln}):

\paragraph{Prompt-Level Constraints (Skill Protocol).}
(1) \textbf{Plan Gate:} before calling any locomotion tool in VLN, the skill instructs the agent to inspect the initial RGB-D view, initialize online mapping, and write an ordered checklist of 3--8 verifiable subgoals.
(2) \textbf{Ground-then-Navigate:} rather than guessing metric coordinates, the VLM emits normalized open-floor coordinates $(u,v) \in [0,1000]^2$ (top-left origin) in text before invoking \texttt{navigate\_to\_image\_point}.
(3) \textbf{Visual-Geometric Verification:} on each \texttt{get\_observation}, the server overlays a blue-to-red (early-to-late) robot trail on the occupancy map and appends a structured \texttt{motion\_check} summary; paired with \texttt{get\_pose\_history(expected\_turn=...)}, the skill instructs the VLM to verify room entry, turn direction (left increases yaw, right decreases yaw), and landmark passage before advancing subgoals.

\paragraph{Server-Enforced Guards (Hard Runtime Invariants).}
(1) \textbf{Floor-Pick Geometry Validation:} \texttt{navigate\_to\_image\_point} denormalizes $(u,v)$, backprojects via live depth, and rejects pixels whose 3D height falls outside $[-0.35, 0.55]\text{ m}$, whose vertical image ratio is above the floor band ($v/H < 0.28$), or whose grid cell is \texttt{OCCUPIED}.
(2) \textbf{Two-Failure Local Recovery Override:} \texttt{mcp\_vlnce} tracks consecutive geometric/follower failures (\texttt{pick\_not\_on\_traversable\_floor}, unreachable A* goal, or follower stalls \texttt{forward\_blocked}/\texttt{no\_progress}/\texttt{turn\_stuck}). Upon two consecutive failures, the server \emph{hard-locks} into \texttt{local\_mode=true}, rejecting further calls to \texttt{navigate\_to\_image\_point}, \texttt{plan\_to\_pose}, and \texttt{follow\_path} and returning deterministic obstacle-aware discrete \texttt{suggested\_actions}. Only executing discrete recovery clears \texttt{local\_mode}.
(3) \textbf{Exploration Mutual Exclusion \& Truth Isolation:} manual locomotion is blocked while background autonomous mapping runs, cross-episode POI recall tools are excluded from VLN evaluation, and simulator ground-truth metrics remain strictly quarantined from agent tools.

\begin{algorithm}[htbp]
\caption{Nav-RUA Instruction Following (\texttt{vln-instruction-nav})}
\label{alg:vln}
\small
\begin{algorithmic}[1]
\Require Natural-language episode instruction $\mathcal{I}$
\State Call \texttt{get\_episode\_info}, \texttt{get\_observation}, and \texttt{ensure\_mapping}(\texttt{map\_scene\_id})
\State Emit ordered subgoal checklist $\mathcal{P} = [g_1, \dots, g_m]$ ($3 \le m \le 8$) \Comment{\emph{Prompt Plan Gate}}
\State $k \gets 1$
\While{$k \le m$}
  \State Inspect RGB, blue-to-red trail on occupancy map, \texttt{motion\_check}, and \texttt{get\_pose\_history}
  \If{visual and geometric evidence confirm $g_k$ is satisfied}
    \State $k \gets k + 1$
  \ElsIf{server enforces \texttt{local\_mode=true} (2 consecutive geometric/follow failures)}
    \State Execute discrete \texttt{suggested\_actions} \Comment{\emph{Server-enforced recovery; clears local mode}}
  \Else
    \State Ground open-floor pixel $(u,v) \in [0, 1000]^2$ advancing $g_k$
    \State Call \texttt{navigate\_to\_image\_point}$(u, v, \text{follow}=\texttt{true})$ \Comment{\emph{Floor check $\to$ Soft A* $\to$ Follower}}
  \EndIf
\EndWhile
\State Execute \textsc{Stop}
\end{algorithmic}
\end{algorithm}

\FloatBarrier
\needspace{5\baselineskip}
\section{Persistent Scene Atlas: Memory Construction and Reuse}
\label{sec:atlas}

\begin{figure}[htbp]
  \centering
  \includegraphics[width=\textwidth]{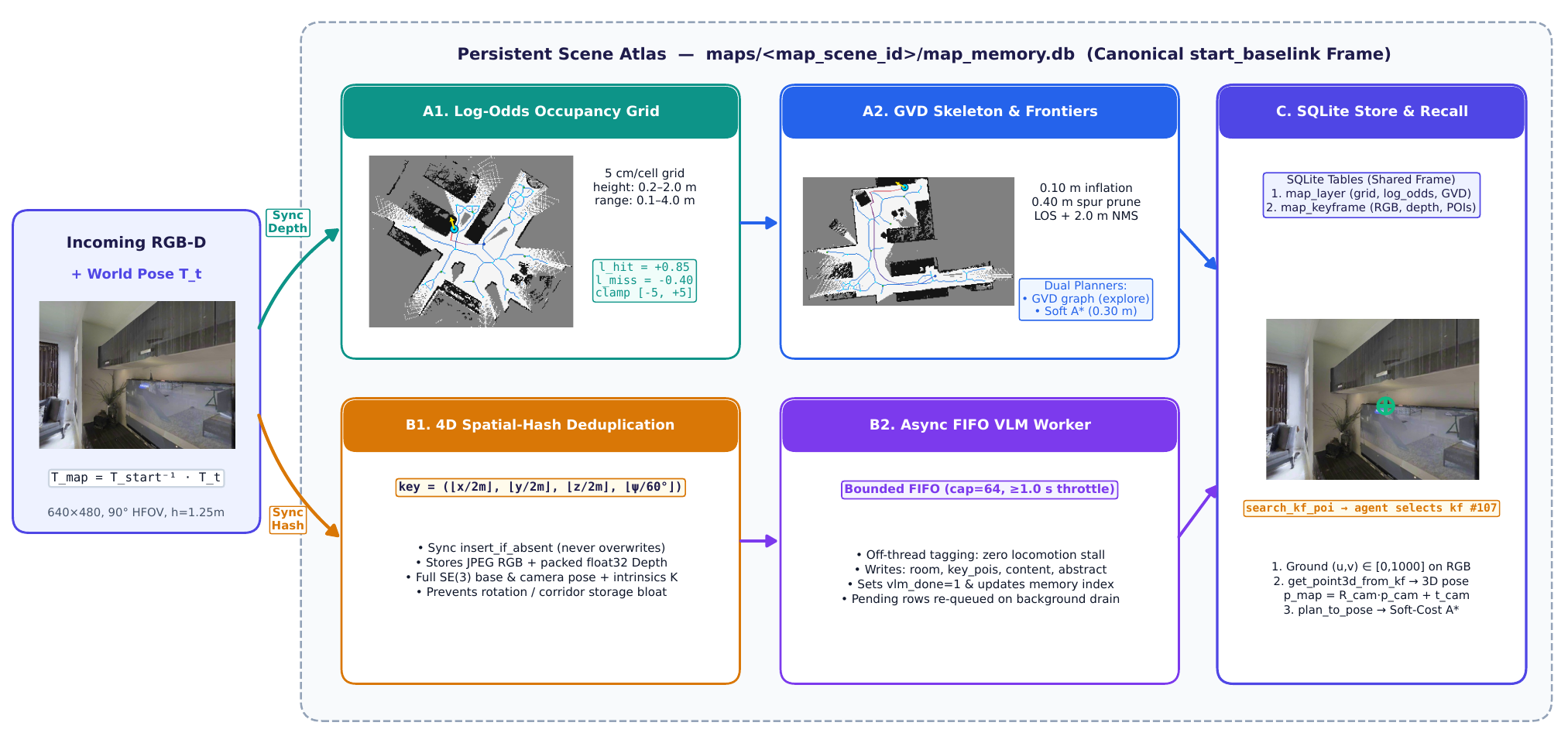}
  \caption{\textbf{Persistent Scene Atlas construction and recall pipeline (with real Habitat-Sim maps and RGB frames).} Every incoming RGB-D observation transformed into \texttt{start\_baselink} feeds two parallel branches: \textbf{(A)} synchronous log-odds occupancy fusion ($5\text{ cm}$ grid) and GVD skeleton/frontier extraction persisted to \texttt{map\_layer}; and \textbf{(B)} synchronous 4D spatial-angular keyframe hashing ($2\text{ m} / 60^\circ$ bins, \texttt{insert\_if\_absent}) paired with a non-blocking bounded FIFO VLM worker that writes room/POI metadata to \texttt{map\_keyframe}. \textbf{(C)} Both layers live in one portable SQLite database enabling direct 3D backprojection and soft-cost A* recall across runs.}
  \label{fig:atlas}
\end{figure}

The core architectural thesis of Nav-RUA is that spatial memory should act as a \emph{persistent, cross-task knowledge artifact} rather than ephemeral per-episode state.
Figure~\ref{fig:atlas} illustrates how Nav-RUA constructs its \textbf{Persistent Scene Atlas} (\texttt{maps/<map\_scene\_id>/map\_memory.db}) through two parallel write paths anchored in one canonical coordinate frame.

\subsection{How the Persistent Scene Atlas Is Constructed}

\paragraph{1. Canonical Coordinate Anchoring (\texttt{start\_baselink}).}
When a scene atlas is created for a building \texttt{map\_scene\_id}, the robot's initial world pose $T_{\text{start}} \in \mathrm{SE}(3)$ defines the permanent \texttt{start\_baselink} frame (Y-up, initial heading facing $-Z$, right facing $+X$).
Every subsequent world pose $T_t$ is transformed into map coordinates via $T_{\text{map}} = T_{\text{start}}^{-1} T_t$, yielding planar pose $(x, z, \psi)$ with unit forward vector $\text{forward}(\psi) = (-\sin\psi, -\cos\psi)$, where left turns increase yaw $\psi$ and right turns decrease it.
Because $T_{\text{start}}$ is serialized inside the SQLite metadata (\texttt{map\_layer.meta\_json}), any later session calling \texttt{start\_mapping(resume=True)} or \texttt{load\_map} re-enters the exact same metric coordinate frame without map re-registration.

\paragraph{2. Geometric Branch: Log-Odds Occupancy and GVD Topology (\texttt{map\_layer}).}
On each depth update, valid pixels within range $[0.1, 4.0]\text{ m}$ and local agent-frame height $[0.2, 2.0]\text{ m}$ (excluding floor and ceiling, subsampled at stride $8\times 8$ for real-time speed) are backprojected into \texttt{start\_baselink} and ray-cast into a $0.05\text{ m}$ 2D occupancy grid that dynamically expands as the robot explores.
Each cell's log-odds value $L(c)$ is updated with $l_{\text{hit}} = +0.85$ at obstacle hits and $l_{\text{miss}} = -0.40$ along free sensor rays, clamped to $[-5.0, +5.0]$, and discretized at $\pm 0.5$ into \texttt{OCCUPIED} ($+1$), \texttt{FREE} ($0$), and \texttt{UNKNOWN} ($-1$).

Whenever topology refreshes (at goal arrivals or exploration legs), obstacles are inflated by $0.10\text{ m}$ and thinned into a Generalized Voronoi Diagram (GVD) skeleton over known free space, pruning short spurs ($<0.40\text{ m}$) to isolate clean topological junctions and endpoints.
A GVD node qualifies as a \emph{frontier} if it lies within $1.5\text{ m}$ of unknown space and maintains unobstructed line-of-sight (evaluated at a narrower $0.15\text{ m}$ LOS radius so doorway-width openings are not sealed prematurely).
At each frontier candidate, Nav-RUA sweeps headings every $15^\circ$ over the $90^\circ$ HFOV to find the maximum-gain viewing yaw and ranks candidates by a distance- and heading-weighted utility:
\begin{equation}
  U(f) = \frac{\text{gain}(f)}{(1 + d(f))^{2.5}} \cdot \Bigl((1 - w_h) + w_h \cdot \tfrac{1 + \cos\Delta\psi(f)}{2}\Bigr), \quad w_h = 0.85,
\end{equation}
followed by greedy non-maximum suppression within a $2.0\text{ m}$ disk to avoid redundant nearby frontiers.
The latest occupancy grid, log-odds array, GVD mask, topological nodes, frontiers, and $T_{\text{start}}$ are checkpointed directly into SQLite's \texttt{map\_layer} table (and tightly cropped with a $1.0\text{ m}$ margin on \texttt{save\_map}).

Nav-RUA deliberately pairs two planners over this single grid: exploration legs route strictly along the connected \textbf{GVD skeleton graph}, whereas goal-directed calls (\texttt{navigate\_to\_image\_point}, \texttt{plan\_to\_pose}) run \textbf{soft-cost grid A*} over $0.30\text{ m}$-inflated occupancy with sharply tiered traversal costs (\texttt{FREE}$=1.0$, \texttt{UNKNOWN}$=5.0$, \texttt{OCCUPIED}$=20.0$), preferring verified corridors while preventing minor depth blind spots or doorway noise from falsely declaring valid targets unreachable.

\paragraph{3. Semantic Keyframe Branch: 4D Spatial Hashing and Async FIFO VLM Enrichment (\texttt{map\_keyframe}).}
In parallel with depth fusion---not downstream of GVD---Nav-RUA builds a sparse, metrically grounded visual memory.
To prevent in-place $360^\circ$ scans or slow corridors from flooding storage with near-duplicate frames, each observation pose $(x, y, z, \psi)$ in \texttt{start\_baselink} is quantized by \texttt{SpatialHasher} into a discrete 4D spatial-angular bin:
\begin{equation}
  \kappa(x, y, z, \psi) = \left(\left\lfloor \frac{x}{2.0\text{ m}} \right\rfloor,\ \left\lfloor \frac{y}{2.0\text{ m}} \right\rfloor,\ \left\lfloor \frac{z}{2.0\text{ m}} \right\rfloor,\ \left\lfloor \frac{\psi}{60^\circ} \right\rfloor\right).
\end{equation}
Before touching disk, an in-memory \texttt{SpatialMemoryIndex} checks $\kappa$ in $O(1)$.
If the bin is unoccupied, \texttt{ExploreMapper} performs a synchronous \texttt{insert\_if\_absent} into SQLite's \texttt{map\_keyframe} table (existing cells are never overwritten), storing: (i) JPEG-compressed RGB (quality 85), (ii) packed little-endian \texttt{float32} depth, (iii) full $\mathrm{SE}(3)$ agent-base and optical camera poses $(R_{\text{cam}}, t_{\text{cam}})$ in \texttt{start\_baselink}, and (iv) camera intrinsics $(f_x, f_y, c_x, c_y)$.

Semantic annotation is completely decoupled from robot motion via a background daemon thread (\texttt{VlmFifoWorker}).
Newly inserted keyframe IDs are pushed non-blockingly into a bounded FIFO queue (capacity 64, minimum $1.0\text{ s}$ ingest interval).
The worker pops each ID, decodes its RGB JPEG, queries the VLM off-thread to extract a structured \texttt{room} label, \texttt{key\_pois} list, free-form \texttt{content}, and compact \texttt{abstract}, updates SQLite (\texttt{vlm\_done=1}), and refreshes the in-memory index.
Any row skipped by the FIFO throttle remains persisted with \texttt{vlm\_done=0} and is automatically re-enqueued during background draining, so VLM latency never stalls locomotion or mapping.

\paragraph{4. Cross-Run Keyframe Recall and 3D Unprojection.}
When a subsequent request arrives in a mapped scene, \texttt{object-goal-mapped} loads \texttt{map\_memory.db} and queries \texttt{search\_kf\_poi}, which returns a paginated index of keyframe IDs and annotated points of interest (\texttt{\{id, key\_pois\}}) without transferring binary RGB/depth blobs.
Rather than relying on rigid server-side substring filtering, the agent selects semantically relevant candidates (including synonyms), confirms metadata via \texttt{get\_kf\_content}, inspects candidate RGB observations via \texttt{get\_kf\_rgb}, and grounds the target object center $(u, v) \in [0, 1000]^2$.
Calling \texttt{get\_point3d\_from\_kf} denormalizes $(u, v)$, samples a valid $3\times 3$ depth neighborhood $d$ from the stored float32 depth blob, constructs optical coordinates $p_{\text{cam}} = \bigl((u'-c_x)d/f_x,\ -(v'-c_y)d/f_y,\ -d\bigr)^\top$, and maps the target directly into the shared atlas frame:
\begin{equation}
  p_{\text{map}} = R_{\text{cam}} p_{\text{cam}} + t_{\text{cam}},
\end{equation}
returning a directly plannable planar goal $(x_g, z_g)$ and facing yaw $\psi_g$ for soft-cost A* (\texttt{plan\_to\_pose} $\to$ \texttt{follow\_path}).
If stored visual evidence is insufficient, no POI matches the target category, or depth at the grounded pixel is invalid, the skill forbids guessing from room names alone and allows the agent to inspect another candidate frame or resume active frontier search.

\subsection{Task-Adaptive Exploration Loops over One Geometric Substrate}

\begin{figure}[htbp]
  \centering
  \includegraphics[width=\textwidth]{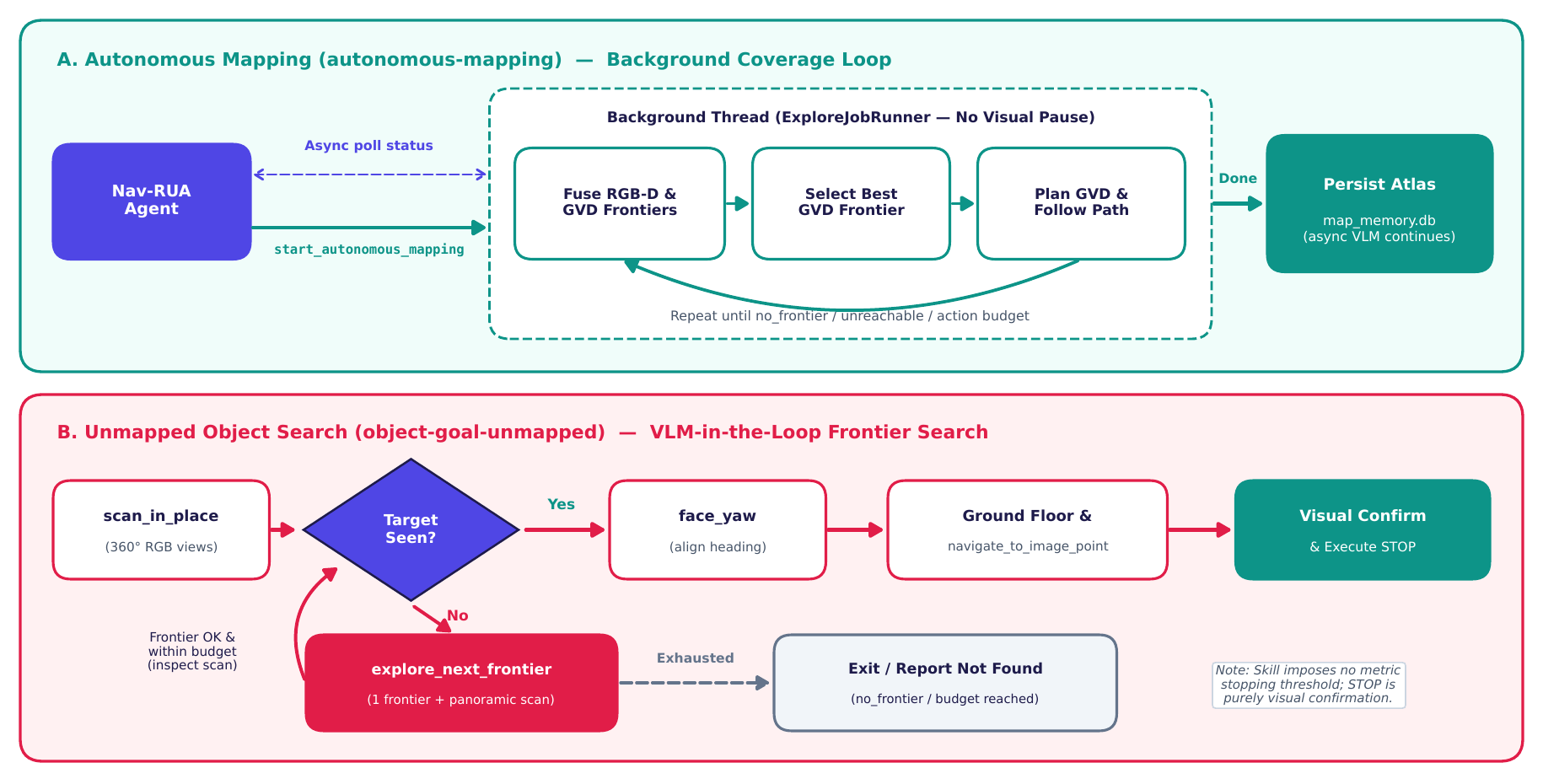}
  \caption{\textbf{Task-adaptive dual exploration loops over the identical Scene Atlas.} \textbf{(A) \texttt{autonomous-mapping}:} the agent launches a background explorer once and asynchronously polls status while the worker continuously fuses depth, selects GVD frontiers, and persists \texttt{map\_memory.db}. \textbf{(B) \texttt{object-goal-unmapped}:} the VLM stays in the outer loop, advancing strictly one frontier per step via \texttt{explore\_next\_frontier} and inspecting every panoramic scan until visual confirmation triggers approach and \textsc{Stop} (or frontier/budget exhaustion exits cleanly).}
  \label{fig:loops}
\end{figure}

Figure~\ref{fig:loops} highlights why \emph{autonomous mapping} and \emph{unmapped object search} require distinct control loops even though they share the exact same occupancy grid and GVD frontier generator.
In \texttt{autonomous-mapping}, spatial coverage is the goal: \texttt{start\_autonomous\_mapping} hands locomotion to a continuous background thread (\texttt{ExploreJobRunner}) while the agent polls status and terminates once geometry is persisted---explicitly distinguishing frontier exhaustion (\texttt{no\_frontier}) from unreachable frontiers or step budgets without blocking on remaining async VLM captions.
In \texttt{object-goal-unmapped}, running a blind background sweep would walk right past target objects without stopping.
Instead, the skill keeps the VLM in the outer loop: starting with \texttt{scan\_in\_place}, it calls \texttt{explore\_next\_frontier} strictly \emph{one frontier at a time}, inspecting every returned panoramic view; if frontiers or budget are exhausted, it exits cleanly, whereas visual confirmation halts exploration, aligns via \texttt{face\_yaw}, grounds open floor in front of the target, approaches via \texttt{navigate\_to\_image\_point}, and executes \textsc{Stop} upon close-range visual confirmation.

\FloatBarrier
\needspace{5\baselineskip}
\section{Experiments}
\label{sec:experiments}

\subsection{Evaluation Protocol and Scope Transparency}

Both cleared-map main benchmarks (Sections~\ref{sec:exp-vln}--\ref{sec:exp-obj}) run on frozen \texttt{DeepSeek-V4.1-Flash} through \texttt{ProviderGateway}, \texttt{mcp\_vlnce}, and our Habitat-Sim service under a per-episode execution timeout.
Timeouts, skipped episodes, and transport errors remain in the denominator ($n=100$).
To evaluate zero-shot per-skill performance cleanly, the batch runners inject the task skill directly (\texttt{opennav\_batch.py} attaches \texttt{vln-instruction-nav}; \texttt{objectnav\_batch.py} attaches \texttt{object-goal-unmapped}) and clear the scene map directory before every episode.
Thus, these two main batches quantify single-episode skill execution rather than automatic four-way skill routing.
In Section~\ref{sec:exp-reuse}, we separately analyze an observational sequential ObjectNav run on the same 100 episodes with scene atlases retained across episodes; because that run differed in its per-episode timeout configuration, dual-skill prompting (\texttt{object-goal-mapped} + \texttt{object-goal-unmapped}), direct \texttt{deepseek-flash} endpoint, and simulator step displacements relative to the cleared-map run, we treat Section~\ref{sec:exp-reuse} strictly as a descriptive step- and behavior-level analysis rather than a controlled ablation or replacement benchmark score.

We report Navigation Error (NE, in meters), Oracle Success Rate (OS / OSR, \%), Success Rate (SR, \%), and Success weighted by Path Length (SPL, scaled $0$--$100$, $\text{SPL}_i = \mathbb{I}[\text{success}_i] \cdot g_i / \max(g_i, p_i)$).
To prevent subtle protocol ambiguities, we note two exact implementation details verified directly against our raw trajectories and simulator code (\texttt{vlnce/env.py}):
\begin{itemize}
  \item \textbf{Instruction Following (\texttt{OpenNav-100}):} 100 episodes from R2R-CE \texttt{val-unseen} across 10 Matterport3D scenes~\cite{qiao2025opennav}, evaluated with the standard $3.0\text{ m}$ VLN-CE goal radius. Following standard VLN-CE convention~\cite{krantz2022sim2sim}, we compute final \textbf{NE using geodesic distance on the navigation mesh} directly from the raw simulator trajectory files (yielding \textbf{3.84 m}, rather than the $3.29\text{ m}$ Euclidean distance logged by the batch runner).
  \item \textbf{Unmapped Object Search (\texttt{ObjectNav-100}):} A fixed-seed (seed 42) sample of 100 single-floor episodes ($\Delta y \le 1.5\text{ m}$, sampled from 1{,}897 single-floor out of 2{,}195 MP3D validation episodes to match our 2D planar occupancy map) across 11 scenes. As noted in Section~3, our skill enforces no hardcoded stopping distance. Externally, our custom Habitat evaluator (\texttt{vlnce/env.py}) scores post-\textsc{Stop} success when the final agent position lies within the benchmark goal radius ($1.0\text{ m}$ Euclidean distance) of any annotated target instance or precomputed viewpoint, whereas intermediate pre-\textsc{Stop} steps log distance to the primary episode goal coordinate. Re-evaluating all trajectories post-hoc against the unified full goal set confirms identical \textbf{58.0\% SR} and \textbf{24.8 SPL}, with consistent all-goal diagnostic OSR rising slightly from 60.0\% to 61.0\% and mean closest-goal Euclidean distance shifting from $2.73\text{ m}$ to $2.57\text{ m}$. Because standard Habitat ObjectNav uses geodesic distance to viewpoints and a fixed 500-step cap, we clearly designate our results as a custom subset protocol rather than an official full-split leaderboard ranking.
\end{itemize}

\subsection{Instruction Following on R2R-CE (\texttt{OpenNav-100})}
\label{sec:exp-vln}

\begin{table}[htbp]
  \centering
  \footnotesize
  \setlength{\tabcolsep}{4.8pt}
  \caption{\textbf{Training-free agentic navigators on R2R-CE.} HarnessVLN numbers are from Table~2 of~\cite{chen2026harnessvln}; Navigent numbers are from Tables~1--2 of~\cite{zhou2026navigent}. All NE values use geodesic distance on the navigation mesh. Differences in episode subsets, observation configurations, and action budgets preclude a direct ranking across rows.}
  \label{tab:agents}
  \begin{tabular}{@{}l l l l r r r r@{}}
    \toprule
    \rowcolor{tblhead}
    \textbf{Method} & \textbf{Frozen Backbone} & \textbf{Memory / Map} & \textbf{Split} & \textbf{NE$\downarrow$} & \textbf{OS$\uparrow$} & \textbf{SR$\uparrow$} & \textbf{SPL$\uparrow$} \\
    \midrule
    \multicolumn{8}{@{}l}{\emph{\color{muted} Full \texttt{val-unseen} split (1,839 episodes)}} \\
    HarnessVLN~\cite{chen2026harnessvln} & GPT-5.5 & Events + ST Graph & Full val-unseen & 4.08 & 70.7 & 59.6 & 43.6 \\
    \rowcolor{tblband}
    Navigent~\cite{zhou2026navigent} & GPT-6 & Visited Nodes (no map) & Full val-unseen & 2.22 & 86.1 & 84.0 & 72.9 \\
    \midrule
    \multicolumn{8}{@{}l}{\emph{\color{muted} 100-episode subsets}} \\
    HarnessVLN~\cite{chen2026harnessvln} & GPT-5.5 & Events + ST Graph & Rand100 & 4.24 & 77.0 & 58.0 & 35.8 \\
    \rowcolor{tblband}
    Navigent~\cite{zhou2026navigent} & GPT-6 & Visited Nodes (no map) & Open-Nav100 & 3.54 & 85.0 & 82.0 & 72.3 \\
    \midrule
    \rowcolor{ourrow}
    \textbf{Nav-RUA (Ours)} & \textbf{DeepSeek-V4.1-Flash} & \textbf{Scene Atlas} & \textbf{OpenNav-100} & \textbf{3.84} & \textbf{69.0} & \textbf{63.0} & \textbf{40.2} \\
    \bottomrule
  \end{tabular}
\end{table}

On \texttt{OpenNav-100} (Table~\ref{tab:agents}), Nav-RUA succeeds on \textbf{63 of 100 episodes} (\textbf{63.0\% SR}), with \textbf{69.0\% OSR}, mean geodesic \textbf{NE of 3.84 m} (exact $3.841\text{ m}$), and \textbf{40.2 SPL} (exact $40.22$).
Across all 100 episodes, mean geodesic distance is $8.99\text{ m}$, mean traveled path is $17.66\text{ m}$, and mean step count is $186.7$.
On the 63 successful episodes, mean final geodesic error is $1.06\text{ m}$ (well inside the $3.0\text{ m}$ radius) and mean traveled path is $16.48\text{ m}$ versus mean geodesic $8.58\text{ m}$ (ratio of means $1.92\times$; median per-episode ratio $1.44\times$).

Inspecting all 100 raw simulator trajectories yields an exact mutually exclusive outcome breakdown (Figure~\ref{fig:diag}a): \textbf{63 successes}, \textbf{9 timeouts} (2 oracle near-misses, 7 non-oracle), \textbf{4 skipped or transport-interrupted runs} (3 clean skips + 1 transport error \texttt{ep\_52}), \textbf{4 oracle near-misses} (entered the $3.0\text{ m}$ radius but stopped outside), \textbf{17 non-oracle clean stops}, and \textbf{3 episodes that terminated without ever issuing \textsc{Stop}} (\texttt{ep\_150}, whose final action was \texttt{TURN\_RIGHT} at step 12, and \texttt{ep\_403}/\texttt{ep\_1084}, which ended at \texttt{RESET} with 0 moves).
These three trajectories surface an important agent-harness lesson: \emph{finishing a conversational turn does not guarantee that the robot completed its navigation protocol by invoking \textsc{Stop}}.

Nav-RUA achieves competitive results under its evaluation setting, while differences in episode selection, observation configurations, and action budgets preclude a direct ranking against HarnessVLN's \texttt{Rand100} or full-split baselines.
Navigent achieves substantially higher instruction accuracy (82.0\% SR / 72.3 SPL on \texttt{Open-Nav100}; 84.0\% SR / 72.9 SPL full) using frozen \texttt{GPT-6} and multi-round offline critic self-improvement without dense mapping, whereas Nav-RUA deliberately invests in a reusable geometric-semantic atlas shared across four tasks on a lightweight flash model.
Table~\ref{tab:vln} provides additional scale context against trained monocular and panoramic VLN policies copied from Qwen-RobotNav~\cite{qwen2026robotnav}.

\begin{table}[htbp]
  \centering
  \footnotesize
  \setlength{\tabcolsep}{6pt}
  \caption{\textbf{Contextual reference against trained VLN policies on R2R-CE \texttt{val-unseen}.} Rows above the rule are copied from Table~1 of Qwen-RobotNav~\cite{qwen2026robotnav} on the full split (1,839 episodes). Nav-RUA (bottom row) is training-free on \texttt{OpenNav-100} with forward RGB-D and geodesic NE.}
  \label{tab:vln}
  \begin{tabular}{@{}l c r r r r@{}}
    \toprule
    \rowcolor{tblhead}
    \textbf{Method} & \textbf{Observation} & \textbf{NE$\downarrow$} & \textbf{OS$\uparrow$} & \textbf{SR$\uparrow$} & \textbf{SPL$\uparrow$} \\
    \midrule
    \multicolumn{6}{@{}l}{\emph{\color{muted} Full \texttt{val-unseen}, trained monocular policies}} \\
    NaVid~\cite{zhang2024navid} / Uni-NaVid~\cite{zhang2025uninavid} & Mono RGB & 5.72 / 5.58 & 49.2 / 53.3 & 41.9 / 47.0 & 36.5 / 42.7 \\
    \rowcolor{tblband}
    NaVILA~\cite{cheng2025navila} / StreamVLN~\cite{wei2025streamvln} & Mono RGB & 5.22 / 4.98 & 62.5 / 64.2 & 54.0 / 56.9 & 49.0 / 51.9 \\
    DualVLN~\cite{wei2025dualvln} / InternVLA-N1~\cite{cai2025internvla} & Mono RGB & 4.05 / 4.83 & 70.7 / 63.3 & 64.3 / 58.2 & 58.5 / 54.0 \\
    \rowcolor{tblband}
    Qwen-RobotNav-4B / 8B~\cite{qwen2026robotnav} & Mono RGB & 4.22 / 4.36 & 73.6 / 72.7 & 66.9 / 65.7 & 60.5 / 59.6 \\
    \midrule
    \multicolumn{6}{@{}l}{\emph{\color{muted} Full \texttt{val-unseen}, trained panoramic policies}} \\
    NavFoM~\cite{zhang2025navfom} / ABot-N0~\cite{chu2026abot} & Pano RGB & 4.61 / 3.78 & 72.1 / 70.8 & 61.7 / 66.4 & 55.3 / 63.9 \\
    \rowcolor{tblband}
    OmniNav~\cite{xue2025omninav} / AstraNav-World~\cite{chen2025astranav} & Pano RGB & 3.74 / 3.86 & 74.6 / 73.9 & 69.5 / 67.9 & 66.1 / 65.4 \\
    Qwen-RobotNav-4B / 8B~\cite{qwen2026robotnav} & Pano RGB & 3.80 / 3.53 & 77.2 / 78.5 & 69.5 / 72.1 & 63.6 / 66.6 \\
    \midrule
    \rowcolor{ourrow}
    \textbf{Nav-RUA (Training-free, \texttt{OpenNav-100})} & \textbf{Forward RGB-D} & \textbf{3.84} & \textbf{69.0} & \textbf{63.0} & \textbf{40.2} \\
    \bottomrule
  \end{tabular}
\end{table}

\FloatBarrier
\subsection{Unmapped Object-Goal Navigation on MP3D (\texttt{ObjectNav-100})}
\label{sec:exp-obj}

On the 100 randomly sampled single-floor MP3D ObjectNav episodes (Table~\ref{tab:obj}), Nav-RUA succeeds on \textbf{58 of 100 episodes} (\textbf{58.0\% SR}) with \textbf{24.8 SPL} (exact $24.77$), $60.0\%$ logged OSR ($61.0\%$ consistent all-goal OSR), and $2.73\text{ m}$ logged ($2.57\text{ m}$ consistent) Euclidean NE.
On the 58 successes, mean final stop error is $0.18\text{ m}$ and mean traveled path is $15.46\text{ m}$ versus mean geodesic $5.17\text{ m}$ ($2.99\times$; median per-episode ratio $2.60\times$).
Across all 100 episodes, mean simulator steps are $291.2$.
Mutually exclusive outcomes across the 42 unsuccessful episodes are: \textbf{3 timeouts}, \textbf{8 skipped or transport-interrupted runs} (7 clean skips + 1 transport error \texttt{ep\_71}), \textbf{1 oracle near-miss without \textsc{Stop}} (\texttt{ep\_69}, \texttt{shower}, $\text{NE}=0.91\text{ m}$), and \textbf{30 episodes cleanly terminated via \textsc{Stop} yet scored unsuccessful}.
Table~\ref{tab:cats} shows strong performance on floor-anchored furniture (\texttt{cushion} 100.0\%, \texttt{table} 81.3\%, \texttt{counter} 80.0\%, \texttt{chair} 68.8\%) alongside sharp drops on wall art (\texttt{picture} 33.3\%), cabinetry (\texttt{cabinet} 37.5\%), and bathroom fixtures (\texttt{towel} 25.0\%, \texttt{sink} 20.0\%, \texttt{shower} 16.7\%).

\begin{table}[htbp]
  \centering
  \begin{minipage}[t]{0.48\textwidth}
    \centering
    \footnotesize
    \caption{\textbf{MP3D ObjectNav reference.} Rows above the rule are copied from Table~4 of Qwen-RobotNav~\cite{qwen2026robotnav} (full MP3D val; $\dagger$ denotes depth/odometry). Nav-RUA runs zero-shot on 100 single-floor episodes under our custom subset protocol.}
    \label{tab:obj}
    \begin{tabular}{@{}l r r@{}}
      \toprule
      \rowcolor{tblhead}
      \textbf{Method} & \textbf{SR$\uparrow$} & \textbf{SPL$\uparrow$} \\
      \midrule
      VLFM$^\dagger$~\cite{yokoyama2024vlfm} & 36.4 & 17.5 \\
      \rowcolor{tblband}
      OpenFMNav$^\dagger$~\cite{kuang2024openfmnav} & 37.2 & 15.7 \\
      SG-Nav$^\dagger$~\cite{yin2024sgnav} & 40.2 & 16.0 \\
      \rowcolor{tblband}
      WMNav$^\dagger$~\cite{nie2025wmnav} & 45.4 & 17.2 \\
      CogNav$^\dagger$~\cite{cao2024cognav} & 46.6 & 16.1 \\
      \rowcolor{tblband}
      Qwen-RobotNav-4B~\cite{qwen2026robotnav} & 52.2 & 16.0 \\
      Qwen-RobotNav-8B~\cite{qwen2026robotnav} & 48.8 & 17.7 \\
      \midrule
      \rowcolor{ourrow}
      \textbf{Nav-RUA (MP3D-100, custom)} & \textbf{58.0} & \textbf{24.8} \\
      \bottomrule
    \end{tabular}
  \end{minipage}\hfill
  \begin{minipage}[t]{0.48\textwidth}
    \centering
    \footnotesize
    \caption{\textbf{ObjectNav-100 breakdown by category ($n \ge 4$).} Nineteen episodes across ten smaller categories ($n \le 3$) are included in the overall row; no \texttt{bathtub} or \texttt{clothes} episode fell into the seed-42 sample.}
    \label{tab:cats}
    \begin{tabular}{@{}l r r r r@{}}
      \toprule
      \rowcolor{tblhead}
      \textbf{Category} & \textbf{$n$} & \textbf{SR$\uparrow$} & \textbf{SPL$\uparrow$} & \textbf{NE$\downarrow$} \\
      \midrule
      cushion & 9 & 100.0 & 55.2 & 0.22 \\
      \rowcolor{tblband}
      table & 16 & 81.3 & 33.9 & 0.58 \\
      counter & 5 & 80.0 & 50.2 & 0.57 \\
      \rowcolor{tblband}
      chair & 16 & 68.8 & 19.4 & 1.18 \\
      cabinet & 8 & 37.5 & 14.2 & 3.23 \\
      \rowcolor{tblband}
      picture & 12 & 33.3 & 19.4 & 3.78 \\
      towel & 4 & 25.0 & 8.6 & 3.55 \\
      \rowcolor{tblband}
      sink & 5 & 20.0 & 15.3 & 5.96 \\
      shower & 6 & 16.7 & 1.4 & 5.57 \\
      \midrule
      \rowcolor{ourrow}
      \textbf{All 100 episodes} & \textbf{100} & \textbf{58.0} & \textbf{24.8} & \textbf{2.73} \\
      \bottomrule
    \end{tabular}
  \end{minipage}
\end{table}

\FloatBarrier
\subsection{Action Budget Sensitivity and Path Efficiency Diagnostics}
\label{sec:exp-budget}

\begin{figure}[htbp]
  \centering
  \includegraphics[width=\textwidth]{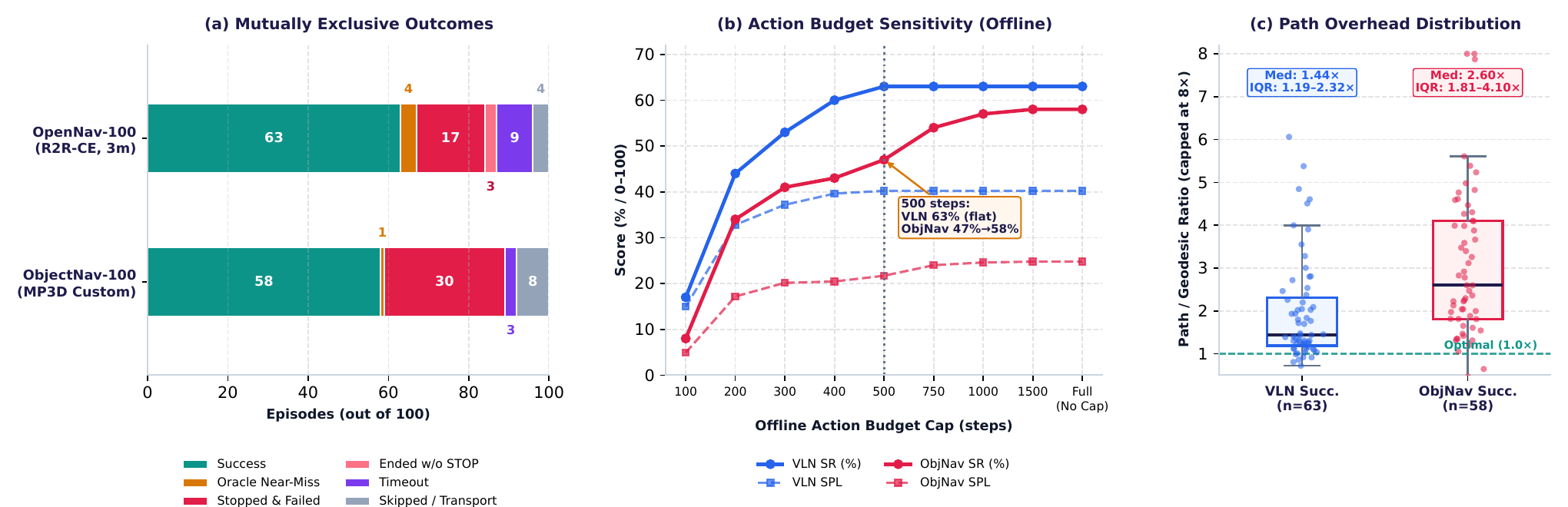}
  \caption{\textbf{Quantitative diagnostics across both 100-episode cleared-map batches.} \textbf{(a)} Mutually exclusive episode outcome breakdown separating VLN's 3 runs that ended without issuing \textsc{Stop} from clean stops, near-misses, timeouts, and skips. \textbf{(b)} Offline action-budget sensitivity curve showing SR and SPL when trajectories exceeding each step cap are scored as failures. \textbf{(c)} Distribution of path-to-geodesic ratios on successful episodes (VLN median $1.44\times$ vs.\ unmapped ObjectNav median $2.60\times$).}
  \label{fig:diag}
\end{figure}

Because our runner does not enforce the fixed 500-step action limit common in Habitat benchmarks (e.g., HarnessVLN~\cite{chen2026harnessvln}), we perform an \textbf{offline action-budget sensitivity analysis} over the recorded trajectories: any episode whose \textsc{Stop} occurs after step cap $B$ is conservatively scored as failed (Figure~\ref{fig:diag}b and Table~\ref{tab:budget}).
On \texttt{OpenNav-100}, all 63 successful episodes finish within 500 steps, so VLN performance is completely invariant at \textbf{63.0\% SR / 40.2 SPL} across $B \in \{500, 750, 1000, \text{Full}\}$.
On \texttt{ObjectNav-100}, however, 21 of 100 episodes exceed 500 steps (up to 1{,}697 steps), including \textbf{11 successful episodes} that locate distant targets in large multi-room homes after step 500.
Offline truncation at $B=500$ therefore yields \textbf{47.0\% SR / 21.7 SPL}, recovering to \textbf{54.0\% / 24.0} at $B=750$ and \textbf{57.0\% / 24.6} at $B=1000$.
Paired with the heavy exploration tail in Figure~\ref{fig:diag}c (unmapped ObjectNav median path ratio $2.60\times$, IQR $1.81\times\text{--}4.10\times$), this sensitivity directly underscores why unmapped search from scratch is step-intensive---and why retaining a Persistent Scene Atlas matters.

\begin{table}[htbp]
  \centering
  \footnotesize
  \setlength{\tabcolsep}{7.5pt}
  \caption{\textbf{Offline action-budget sensitivity analysis.} Existing trajectories are truncated offline at each step cap $B$ (episodes stopping after step $B$ count as failures; this is a diagnostic sensitivity curve rather than re-executed runs).}
  \label{tab:budget}
  \begin{tabular}{@{}l r r r r r r@{}}
    \toprule
    \rowcolor{tblhead}
    \textbf{Task (100 episodes)} & \textbf{$B=200$} & \textbf{$B=300$} & \textbf{$B=500$} & \textbf{$B=750$} & \textbf{$B=1000$} & \textbf{Full (No Cap)} \\
    \midrule
    \texttt{OpenNav-100} (SR\% / SPL) & 44.0 / 32.8 & 53.0 / 37.2 & \textbf{63.0 / 40.2} & 63.0 / 40.2 & 63.0 / 40.2 & \textbf{63.0 / 40.2} \\
    \rowcolor{tblband}
    \texttt{ObjectNav-100} (SR\% / SPL) & 34.0 / 17.2 & 41.0 / 20.2 & \textbf{47.0 / 21.7} & 54.0 / 24.0 & 57.0 / 24.6 & \textbf{58.0 / 24.8} \\
    \bottomrule
  \end{tabular}
\end{table}

\FloatBarrier
\subsection{Cross-Episode Atlas Use in Sequential Object Navigation}
\label{sec:exp-reuse}

We analyzed two runs on the same 100 ObjectNav episodes across all 11 MP3D scenes, matched by episode ID, scene, target category, start position, orientation, and reference geodesic distance.
The first run cleared the atlas before each episode (\texttt{object-goal-unmapped} only).
The second retained \texttt{map\_memory.db} within each scene and attached both \texttt{object-goal-mapped} and \texttt{object-goal-unmapped}, instructing the agent to consult stored keyframes before falling back to active frontier search.
Each of the 11 scenes began without a prior map, leaving \textbf{89 subsequent episodes} with a pre-existing scene atlas (although an existing map neither guarantees that the requested target was previously observed nor that the correct instance is indexed).

\begin{table}[htbp]
  \centering
  \footnotesize
  \setlength{\tabcolsep}{6.0pt}
  \caption{\textbf{Full-batch summary of cleared-atlas vs.\ retained-atlas ObjectNav runs (100 episodes, 11 MP3D scenes).} \emph{Descriptive comparison; execution conditions differed across runs} (timeout configuration, model endpoint, dual-skill prompt, and simulator step displacements). Action counts exclude \texttt{RESET} and include \textsc{Stop}.}
  \label{tab:reuse}
  \begin{tabular}{@{}l r r r r r@{}}
    \toprule
    \rowcolor{tblhead}
    \textbf{Run Setting} & \textbf{$n$} & \textbf{SR (\%)} & \textbf{SPL} & \textbf{Mean Actions} & \textbf{Mean Path (m)} \\
    \midrule
    Cleared Atlas (\texttt{unmapped}) & 100 & 58.0 & 24.77 & 291.23 & 16.72 \\
    \rowcolor{tblband}
    Retained Atlas (dual-skill) & 100 & 62.0 & 35.65 & 200.23 & 17.12 \\
    \bottomrule
  \end{tabular}
\end{table}

\begin{figure}[htbp]
  \centering
  \includegraphics[width=0.98\textwidth]{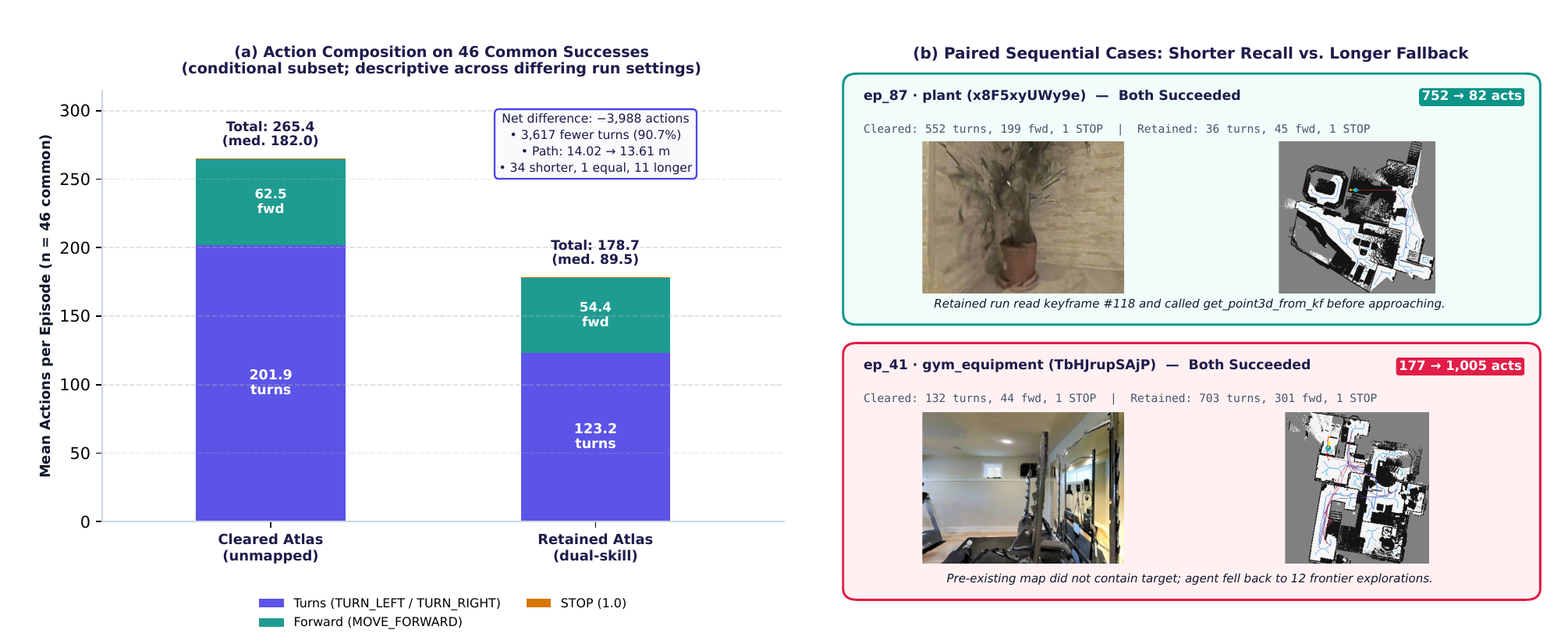}
  \caption{\textbf{Observational analysis of cross-episode atlas use in sequential ObjectNav.} \textbf{(a)} Mean action composition (\texttt{TURN\_LEFT}/\texttt{TURN\_RIGHT}, \texttt{MOVE\_FORWARD}, \textsc{Stop}) on the conditional subset of \textbf{46 common successes} (descriptive across differing run settings): turns account for 3{,}617 of 3{,}988 fewer actions (90.7\%), while mean path length changes little ($14.02 \to 13.61\text{ m}$). \textbf{(b)} Paired real trajectories showing a shorter keyframe-recall episode (\texttt{ep\_87}, \texttt{plant}, $752 \to 82$ actions via keyframe \texttt{\#118}) alongside a longer fallback-search episode (\texttt{ep\_41}, \texttt{gym\_equipment}, $177 \to 1{,}005$ actions).}
  \label{fig:reuse}
\end{figure}

\paragraph{Tool Usage Across the 89 Mapped Episodes.}
In the 89 subsequent episodes with a pre-existing atlas, the agent queried \texttt{search\_kf\_poi} in all \textbf{89/89} episodes, inspected stored RGB keyframes in \textbf{81/89}, and invoked \texttt{get\_point3d\_from\_kf} in \textbf{63/89}.
Over the exact same 89 episodes, \texttt{explore\_next\_frontier} was invoked in \textbf{15/89} episodes in the retained-atlas run versus \textbf{55/89} in the cleared-atlas run.
These counts measure unique per-episode tool invocations rather than verified retrieval hit rates (nor do they prove every inspected keyframe originated from an earlier episode).
Across all 89 subsequent episodes, successes were 53 (cleared) vs.\ 56 (retained), with mean actions 289.31 vs.\ 184.30.

\paragraph{Paired Outcomes and Action Composition.}
Table~\ref{tab:reuse} summarizes all 100 episodes across all 11 scenes (including \texttt{Z6MFQCViBuw}, which scored 0/5 under cleared maps and 3/5 under retained maps).
Paired outcomes are mixed rather than uniformly positive: \textbf{46 episodes succeeded in both runs}, \textbf{16 succeeded only in the retained run}, \textbf{12 succeeded only in the cleared run}, and \textbf{26 failed in both}.
On the conditional subset of \textbf{46 common successes} (Figure~\ref{fig:reuse}a), mean actions were \textbf{265.37} (cleared) vs.\ \textbf{178.67} (retained; medians 182.0 vs.\ 89.5; 34 shorter, 1 equal, 11 longer), and \textbf{257.56} vs.\ \textbf{166.00} on the 41 common successes with a pre-existing map.
Notably, turns dropped from 9{,}286 to 5{,}669 while forward steps shifted only from 2{,}875 to 2{,}504---meaning \textbf{turns accounted for 3{,}617 of the 3{,}988 fewer actions (90.7\%)}, whereas mean path length changed modestly ($14.02 \to 13.61\text{ m}$).
Three paired cases illustrate this behavioral spread: in \texttt{ep\_87} (\texttt{plant}, Figure~\ref{fig:reuse}b top), both runs succeeded while actions dropped from 752 (552 turns) to 82 (36 turns) after inspecting keyframe \texttt{\#118} and backprojecting in 3D; in \texttt{ep\_41} (\texttt{gym\_equipment}, Figure~\ref{fig:reuse}b bottom), the retained run fell back to 12 frontier explorations and required 1{,}005 actions versus 177 cleared actions; and in \texttt{ep\_99} (\texttt{tv\_monitor}), actions dropped from 145 to 73 yet the outcome flipped from success to failure, illustrating why action counts cannot be interpreted independently of task success.

\FloatBarrier
\needspace{5\baselineskip}
\section{Qualitative Analysis and Failure Modes}

\subsection{Authentic Four-Skill Habitat Showcase}

\begin{figure}[htbp]
  \centering
  \includegraphics[width=\textwidth]{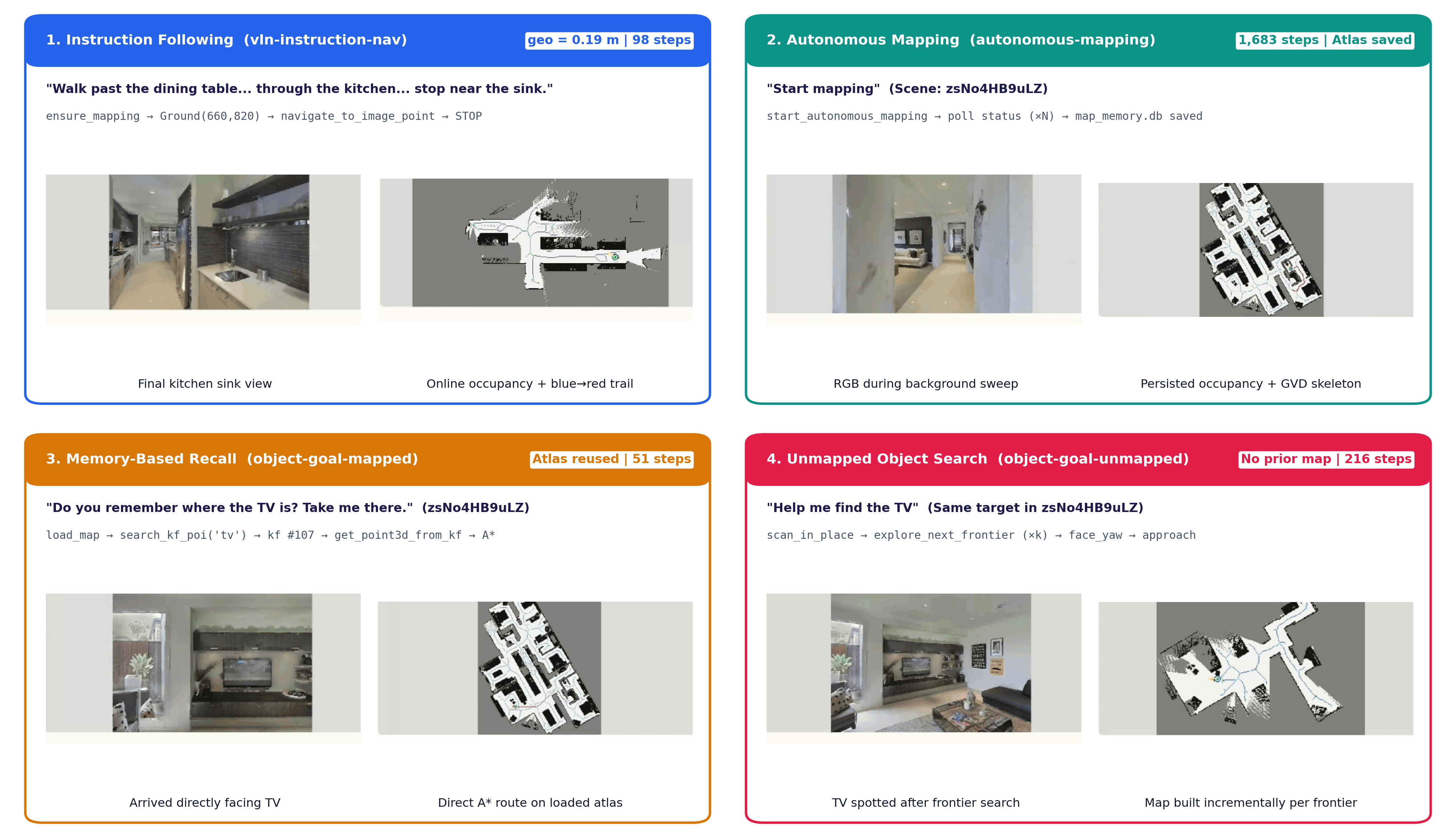}
  \caption{\textbf{Authentic Habitat-Sim rollouts across all four Nav-RUA skills (2$\times$2 layout).} Each card displays the user prompt, executed MCP tool chain, authentic first-person RGB (left), and live occupancy/GVD map (right). Cards 2--4 operate inside the same building (\texttt{zsNo4HB9uLZ}), illustrating how autonomous mapping builds the Scene Atlas, mapped recall reuses it to reach the TV in 51 steps, and unmapped search requires 216 steps from scratch.}
  \label{fig:qual}
\end{figure}

Figure~\ref{fig:qual} showcases authentic simulator frames and occupancy maps across all four skills running on the exact same MCP server.
In \textbf{Card~1 (\texttt{vln-instruction-nav})}, the agent follows a multi-step kitchen route, grounding open floor pixels along the kitchen aisle and tracking its blue-to-red trajectory to stop near the sink at $\text{geo}=0.19\text{ m}$ in 98 steps.
In \textbf{Card~2 (\texttt{autonomous-mapping})}, a single ``Start mapping'' prompt sweeps \texttt{zsNo4HB9uLZ} in the background (1{,}683 steps) and persists the occupancy grid, GVD skeleton, and keyframe memory.
In \textbf{Card~3 vs.\ Card~4}, the robot locates the TV in \texttt{zsNo4HB9uLZ} directly from archived keyframe \texttt{\#107} in \textbf{51 steps} via \texttt{object-goal-mapped}, compared to \textbf{216 steps} of incremental frontier search via \texttt{object-goal-unmapped} when starting from an empty map.

\subsection{Visual Analysis of ObjectNav Failures and Potential Evaluation Mismatches}
\label{sec:casestudy}

\begin{figure}[htbp]
  \centering
  \includegraphics[width=\textwidth]{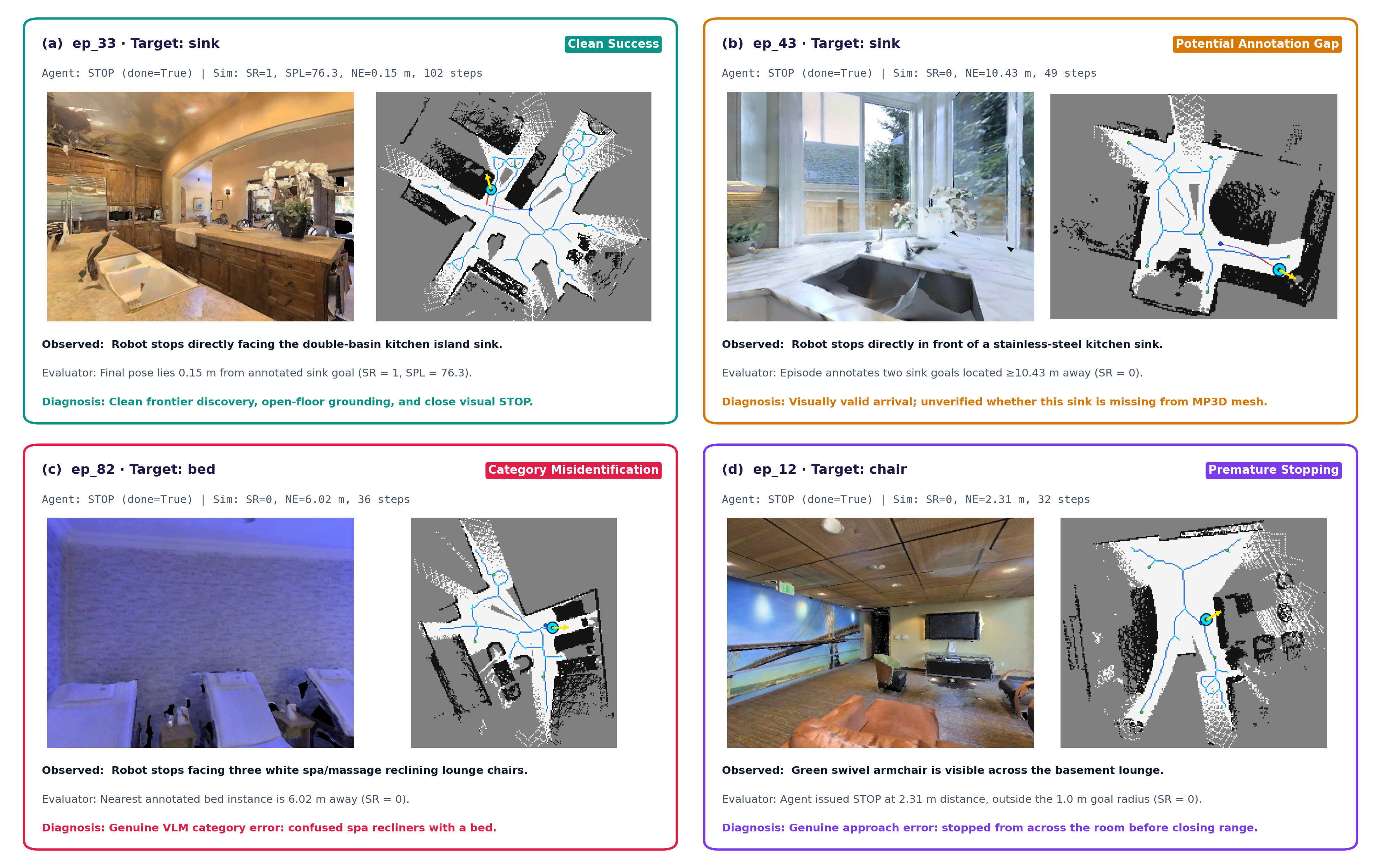}
  \caption{\textbf{Balanced qualitative audit of \texttt{ObjectNav-100} rollouts.} \textbf{(a)} Clean visual and metric success (\texttt{ep\_33}, \texttt{sink}, $\text{NE}=0.15\text{ m}$). \textbf{(b)} Potential annotation gap (\texttt{ep\_43}, \texttt{sink}, $\text{NE}=10.43\text{ m}$). \textbf{(c)} Genuine VLM category misidentification (\texttt{ep\_82}, \texttt{bed} confused with white spa recliners). \textbf{(d)} Genuine premature stopping (\texttt{ep\_12}, \texttt{chair} stopped from $2.31\text{ m}$ away). Each panel separates observed imagery, evaluator metrics, and diagnosis.}
  \label{fig:cases}
\end{figure}

To understand why 30 of the 42 unsuccessful \texttt{ObjectNav-100} episodes terminated via \textsc{Stop} yet received $\text{SR}=0$, we visually inspected the final RGB views and occupancy maps alongside simulator evaluator records.
Crucially, visually spotting an object, recognizing its category correctly, approaching within the benchmark radius, and matching static dataset annotations are distinct conditions that should not be conflated.
Figure~\ref{fig:cases} presents a balanced 2$\times$2 audit covering four representative outcome classes---explicitly separating \emph{observed RGB facts}, \emph{evaluator outputs}, and \emph{diagnostic causes}---with six additional episodes documented in Appendix Figure~\ref{fig:appcases}.

\begin{enumerate}
  \item \textbf{Clean Visual and Metric Success (Panel~a, \texttt{ep\_33}).} Searching for \texttt{sink}, Nav-RUA explores frontiers cleanly, grounds open kitchen floor, and stops facing a double-basin island sink ($\text{NE}=0.15\text{ m}$, $\text{SPL}=76.3$, 102 steps).
  \item \textbf{Potential Annotation Gaps (Panel~b, \texttt{ep\_43}; Appendix~\ref{fig:appcases}a--c).} Also searching for \texttt{sink}, the robot in \texttt{ep\_43} stops directly facing a stainless-steel kitchen sink, yet the evaluator reports $\text{SR}=0$ ($\text{NE}=10.43\text{ m}$), because the episode's goal list contains two annotated sink instances elsewhere in the building. Similar visually plausible arrivals with large reported goal distances occur on wall paintings (\texttt{ep\_30}), bathroom toilets (\texttt{ep\_45}), and utility-room cabinetry (\texttt{ep\_24}). Because endpoint RGB alone cannot verify the underlying 3D semantic mesh without exhaustive mesh inspection, we classify these conservatively as \emph{potential annotation gaps} rather than proven ground-truth errors, and preserve \textbf{58.0\% SR / 24.8 SPL} strictly unaltered.
  \item \textbf{Genuine Category Misidentification and Boundary Ambiguity (Panel~c, \texttt{ep\_82}; Appendix~\ref{fig:appcases}e).} In \texttt{ep\_82} (\texttt{bed}, $\text{NE}=6.02\text{ m}$), the frozen VLM stops in front of three white spa/massage reclining chairs, exhibiting a genuine category misidentification. Elsewhere, cases such as \texttt{ep\_52} (cushioned outdoor patio \texttt{sofa}, $\text{NE}=6.56\text{ m}$) reflect genuine taxonomy boundary ambiguity between everyday visual semantics and MP3D's closed 21-category definitions.
  \item \textbf{Approach, Stopping, and Protocol Failures (Panel~d, \texttt{ep\_12}; Appendix~\ref{fig:appcases}d,f).} In \texttt{ep\_12} (\texttt{chair}, $\text{NE}=2.31\text{ m}$), the robot spots a green swivel armchair across the basement lounge and invokes \textsc{Stop} prematurely without closing range. Conversely, in \texttt{ep\_69} (\texttt{shower}, $\text{OSR}=1$, $\text{NE}=0.91\text{ m}$), the robot enters the goal zone but ends after 604 steps without invoking \textsc{Stop}---mirroring the 3 missing-\textsc{Stop} episodes identified in VLN.
\end{enumerate}

\FloatBarrier
\needspace{5\baselineskip}
\section{Discussion}
\label{sec:discussion}

Beyond aggregate benchmark scores, Nav-RUA surfaces three broader design questions for embodied navigation in the era of rapidly advancing multimodal foundation models.

\subsection{What Should Be Learned and What Should Be Engineered?}

A central tension in embodied AI is deciding which capabilities should be learned end-to-end inside policy weights and which should be guaranteed by deterministic robotics software.
End-to-end navigation policies attempt to absorb spatial memory, obstacle avoidance, path planning, and semantic grounding into one neural network, requiring millions of training trajectories and retraining whenever embodiments or tasks change.
Nav-RUA adopts a deliberately modular boundary: \emph{the role of a foundation model in embodied navigation may not be to replace classical robotics algorithms, but to orchestrate them under open-ended human instructions.}
When locating a television or entering a kitchen, the frozen VLM resolves open-world semantics, subgoal progress, and normalized floor targets, while depth backprojection, log-odds occupancy, GVD frontiers, soft-cost A*, and discrete path following guarantee metric consistency without spending tokens to approximate solved geometry.
This separation is not free: it introduces interface boundaries between perception and planning, relies on reasonably calibrated depth and odometry, and can fail at handoff points---as seen in premature far-range stops (\texttt{ep\_12}) or missing \textsc{Stop} calls (\texttt{ep\_69}).
Still, achieving 63.0\% VLN SR and 58.0\% ObjectNav SR zero-shot on a lightweight flash model suggests that explicit geometric tooling can absorb a substantial share of navigation complexity.

\subsection{Non-Parametric Adaptation via Persistent Spatial Memory}

Standard navigation benchmarks enforce an episodic reset paradigm: initialize, execute one goal, discard all state, and repeat.
Real domestic robots operate differently---a robot operating across sequential requests in one home can retain metric geometry and semantic keyframes inside \texttt{map\_memory.db} while keeping model parameters completely frozen, pointing toward \textbf{non-parametric environmental adaptation}.
At the same time, our sequential ObjectNav observations in Section~\ref{sec:exp-reuse} reveal an important practical nuance: across the 46 common successes, the observed action reduction appeared predominantly in \emph{turns} (90.7\% of the net action gap) rather than proportional path-length shortening ($14.02 \to 13.61\text{ m}$), and episodes whose targets were absent from stored keyframes still triggered extensive fallback search (\texttt{ep\_41}) or ended in fewer steps yet unsuccessfully (\texttt{ep\_99}).
Extending persistent atlases to long-lived deployments also raises concrete systems challenges: static write-once keyframe hashing (\texttt{insert\_if\_absent}) cannot yet handle relocated objects, stale visual snapshots, erroneous VLM tags, or multi-floor transitions (in our sequential sequence, 26 consecutive same-scene task pairs differed by $>1.5\text{ m}$ in starting elevation).
Addressing memory invalidation, floor-aware indexing, and dynamic scene updates---akin to dynamic voxel approaches~\cite{liu2024dynamem}---represents a natural evolution of the Scene Atlas.

\subsection{Model Scaling and the Capability--Latency Trade-off}

Because Nav-RUA decouples the decision backbone from the MCP server and Scene Atlas via \texttt{ProviderGateway}, it poses a concrete systems hypothesis: \emph{better foundation models should make better robots without requiring the entire robotics stack to be retrained.}
Stronger multimodal backbones (such as frontier models like \texttt{GPT-6} or candidate models such as \texttt{GPT-6.3}) may directly reduce visual grounding misses, spatial left/right confusion, and category errors (e.g., \texttt{ep\_82}) while requiring zero changes to occupancy fusion, GVD exploration, or A* planning.
Crucially, however, robotics imposes real-time latency constraints that pure chat benchmarks ignore.
Even with a lightweight flash model (\texttt{DeepSeek-V4.1-Flash}), 9 of 100 VLN episodes hit the per-episode execution timeout; substituting a slower frontier model wholesale could raise per-step latency and API cost enough to degrade overall completion rates despite higher per-turn reasoning accuracy.
Rather than relying on a single monolithic model, our protocol-decoupled gateway naturally motivates \textbf{hierarchical model routing}: retaining fast flash-tier models for routine visual confirmation and asynchronous FIFO keyframe tagging, escalating selectively to stronger reasoning models for complex instruction decomposition or recovery after consecutive failures, and keeping high-frequency locomotion strictly inside deterministic controllers.
Empirically testing this scaling and routing trade-off under matched step budgets remains an important avenue for future work.

\FloatBarrier
\needspace{5\baselineskip}
\section{Limitations and Conclusion}

\paragraph{Limitations and Future Work.}
Three clear boundaries scope this technical report:
(1) \emph{Evaluation Scope and Protocol Parity:} Both zero-shot batches evaluate 100-episode subsets rather than full R2R-CE \texttt{val-unseen} (1{,}839 episodes) or full MP3D ObjectNav (2{,}195 episodes, including multi-floor trajectories), and our ObjectNav evaluator uses a custom Euclidean post-\textsc{Stop} criterion without a fixed 500-step action cap; standard Habitat geodesic re-scoring and full-split evaluation remain next steps.
(2) \emph{Controlled Ablations and Automatic Routing:} Cleared-map batch scripts inject the target skill per benchmark, so automatic four-way skill routing accuracy has not yet been quantitatively benchmarked. Moreover, our sequential ObjectNav comparison in Section~\ref{sec:exp-reuse} is observational because timeout, model endpoint, prompting, and simulator step displacements differed across runs. Controlled ablations isolating prompt-level vs.\ server-enforced guards (Plan Gate, \texttt{motion\_check}, two-failure local mode) and matched-environment three-way memory ablations (no map vs.\ geometry-only vs.\ full semantic Scene Atlas, including unseen-target miss rates and token/call telemetry) are immediate priorities.
(3) \emph{Backbone Generality and Real-World Deployment:} All experiments use frozen \texttt{DeepSeek-V4.1-Flash} with clean simulator depth and odometry; transferring \texttt{mcp\_vlnce} to alternative VLM backbones and physical mobile robots with noisy SLAM poses remains future work.

\paragraph{Conclusion.}
We presented \textbf{Nav-RUA}, a training-free Robot-Use Agent harness that unifies instruction following, autonomous mapping, memory-based object recall, and unmapped object search on a single frozen lightweight VLM (\texttt{DeepSeek-V4.1-Flash}).
By centering all four skills on one protocol-decoupled MCP server and a dual-layer \textbf{Persistent Scene Atlas} constructed via parallel log-odds/GVD mapping and 4D spatially hashed, asynchronously VLM-tagged RGB-D keyframes, Nav-RUA achieves \textbf{63.0\% SR / 40.2 SPL / 3.84 m geodesic NE} on R2R-CE \texttt{OpenNav-100} and \textbf{58.0\% SR / 24.8 SPL} on cleared-map MP3D \texttt{ObjectNav-100} zero-shot.
In a separate sequential ObjectNav batch, the harness actively transitions between querying the retained atlas (all 89 mapped episodes, inspecting stored RGB keyframes in 81) and falling back to frontier search when visual evidence is absent.
More broadly, navigation may ultimately serve not as an isolated benchmark task, but as a reusable spatial capability within a general-purpose robot-use agent.
Code and declarative skill specifications are publicly available at \url{https://github.com/leilegelei1/nav-rua}.


\clearpage
\appendix
\section{Unified MCP Tool Surface and Memory Configuration}

Table~\ref{tab:tools} lists the complete invariant MCP tool surface exposed by \texttt{mcp\_vlnce}, and Table~\ref{tab:atlas_params} summarizes the default geometric and memory construction parameters from \texttt{tools/map/types.py}.

\begin{table}[htbp]
  \centering
  \footnotesize
  \caption{\textbf{Complete unified MCP tool surface on \texttt{mcp\_vlnce}.} Tool signatures remain invariant across all four skills; each declarative skill defines a task-specific invocation policy over the same server.}
  \label{tab:tools}
  \begin{tabular}{@{}>{\raggedright\arraybackslash}p{2.7cm} >{\raggedright\arraybackslash}p{8.6cm} >{\raggedright\arraybackslash}p{3.9cm}@{}}
    \toprule
    \rowcolor{tblhead}
    \textbf{Tool Group} & \textbf{Exposed MCP Primitives} & \textbf{Primary Consuming Skills} \\
    \midrule
    Sense \& Act & \texttt{get\_episode\_info}, \texttt{get\_observation}, \texttt{execute\_action(s)}, \texttt{get\_pose\_history} & All four skills \\
    \rowcolor{tblband}
    Online Map & \texttt{ensure\_mapping}, \texttt{update\_map}, \texttt{map\_status}, \texttt{load\_map}, \texttt{save\_map} & VLN, Search, Recall \\
    Navigate \& Follow & \texttt{navigate\_to\_image\_point}, \texttt{plan\_to\_pose}, \texttt{follow\_path}, \texttt{get\_local\_waypoints} & VLN, Recall, Search (approach) \\
    \rowcolor{tblband}
    Frontier Search & \texttt{scan\_in\_place}, \texttt{explore\_next\_frontier}, \texttt{face\_yaw} & Unmapped Search \\
    Mapping Job & \texttt{start\_autonomous\_mapping}, \texttt{get\_autonomous\_mapping\_status}, \texttt{stop\_autonomous\_mapping} & Autonomous Mapping \\
    \rowcolor{tblband}
    Keyframe Recall & \texttt{search\_kf\_poi}, \texttt{list\_all\_kf\_poi}, \texttt{get\_kf\_content}, \texttt{get\_kf\_rgb}, \texttt{get\_point3d\_from\_kf} & Mapped Recall only \\
    \bottomrule
  \end{tabular}
\end{table}

\begin{table}[htbp]
  \centering
  \footnotesize
  \caption{\textbf{Default Persistent Scene Atlas construction parameters (\texttt{MapperConfig}).}}
  \label{tab:atlas_params}
  \begin{tabular}{@{}l l l@{}}
    \toprule
    \rowcolor{tblhead}
    \textbf{Subsystem} & \textbf{Parameter} & \textbf{Default Value} \\
    \midrule
    Occupancy Fusion & Grid resolution / depth range / height band / stride & $0.05\text{ m}$ / $[0.1, 4.0]\text{ m}$ / $[0.2, 2.0]\text{ m}$ / $8\times 8$ \\
    \rowcolor{tblband}
    Log-Odds Update & $l_{\text{hit}}$ / $l_{\text{miss}}$ / thresholds / clamp & $+0.85$ / $-0.40$ / $\pm 0.50$ / $[-5.0, +5.0]$ \\
    GVD \& Frontiers & GVD inflation / spur prune / LOS radius / NMS & $0.10\text{ m}$ / $0.40\text{ m}$ / $0.15\text{ m}$ / $2.0\text{ m}$ \\
    \rowcolor{tblband}
    Soft-Cost A* & Robot radius / costs (\texttt{FREE}, \texttt{UNKNOWN}, \texttt{OCC}) & $0.30\text{ m}$ / $(1.0,\ 5.0,\ 20.0)$ \\
    Keyframe Memory & 4D spatial hash / async FIFO cap / throttle & $(2.0\text{ m},\ 60^\circ)$ / 64 items / $\ge 1.0\text{ s}$ \\
    \bottomrule
  \end{tabular}
\end{table}

\section{Additional ObjectNav Qualitative Case Studies}

\begin{figure}[H]
  \centering
  \includegraphics[width=0.98\textwidth]{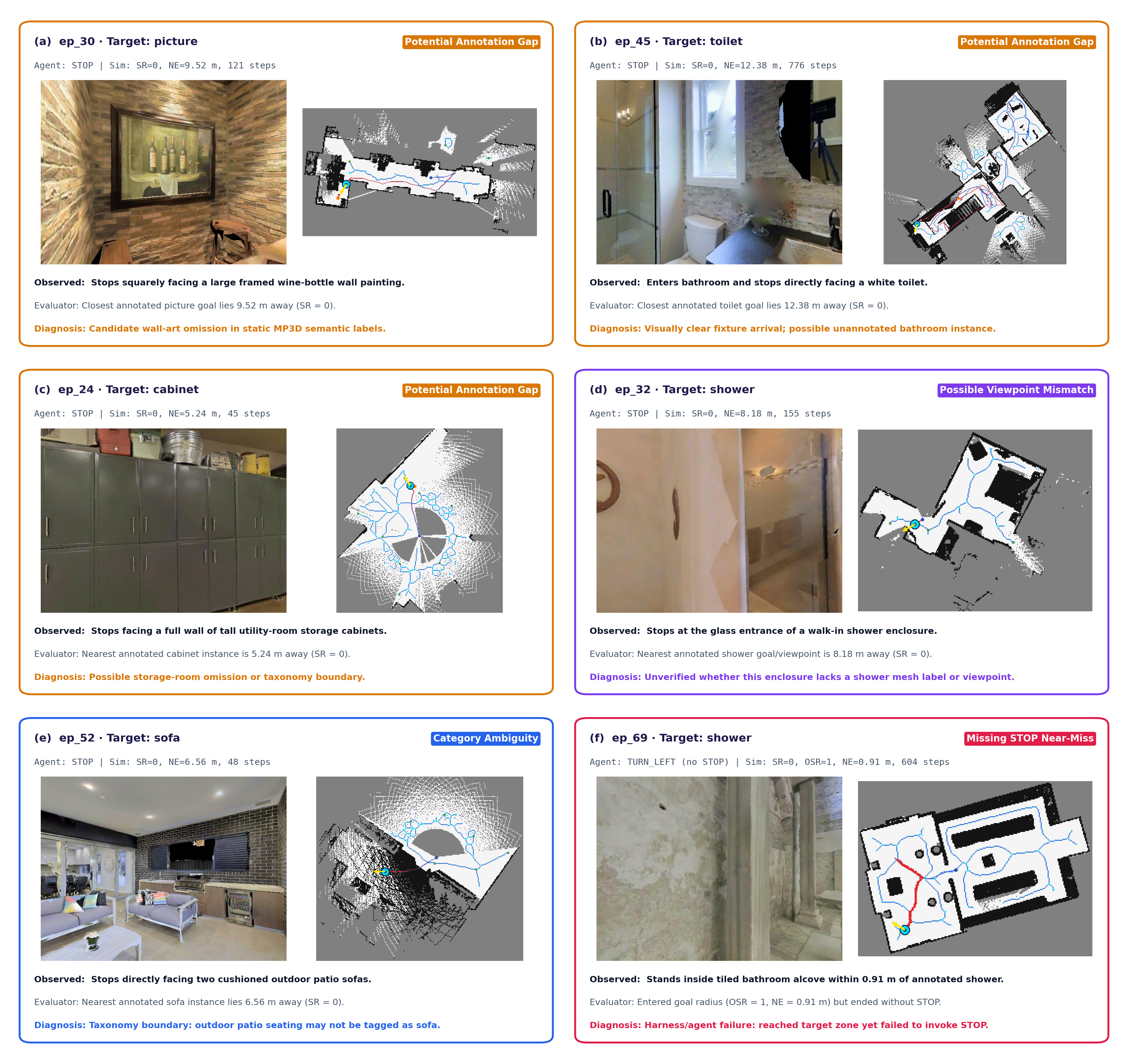}
  \caption{\textbf{Additional \texttt{ObjectNav-100} diagnostic case studies.} Each panel separates visually observed RGB evidence, simulator evaluator outputs, and diagnostic notes without altering official scores (58.0\% SR / 24.8 SPL).}
  \label{fig:appcases}
\end{figure}

Figure~\ref{fig:appcases} documents six additional \texttt{ObjectNav-100} episodes spanning potential annotation gaps (\texttt{ep\_30}, \texttt{ep\_45}, \texttt{ep\_24}), possible viewpoint mismatch (\texttt{ep\_32}), category taxonomy ambiguity (\texttt{ep\_52}), and a missing-\textsc{Stop} oracle near-miss (\texttt{ep\_69}).

\end{document}